\documentclass[11pt]{article}
\usepackage[a4paper,margin=28mm]{geometry}
\usepackage[T1]{fontenc}
\usepackage{lmodern}
\usepackage{microtype}
\usepackage{natbib}

\usepackage{amsmath,amssymb,amsfonts,bm,mathtools}

\newcommand{\R}{\mathbb{R}}

\newcommand{\E}{\mathbb{E}}
\newcommand{\gForests}{\mathcal{F}}   % set of admissible contraction forests
\newcommand{\gG}{\mathcal{G}}          % graph
\newcommand{\gV}{\mathcal{V}}          % vertex set
\newcommand{\gE}{\mathcal{E}}          % edge set
\newcommand{\gC}{\mathcal{C}}          % a cluster / contraction set
\newcommand{\gD}{\mathcal{D}}          % dataset
\newcommand{\gN}{\mathcal{N}}          % neighborhood
\newcommand{\cgG}{\widehat{\mathcal{G}}}
\newcommand{\cgV}{\widehat{\mathcal{V}}}
\newcommand{\cgE}{\widehat{\mathcal{E}}}

\newcommand{\mA}{\mathbf{A}}           % adjacency
\newcommand{\mD}{\mathbf{D}}           % degree
\newcommand{\mL}{\mathbf{L}}           % Laplacian
\newcommand{\mP}{\mathbf{P}}           % coarsening / projection matrix
\newcommand{\mW}{\mathbf{W}}           % weight matrix
\newcommand{\mU}{\mathbf{U}}           % eigenvector matrix / upstream grad
\newcommand{\mLsym}{\mathbf{L}_{\mathrm{sym}}}     % normalized (symmetric) Laplacian
\newcommand{\cmD}{\widehat{\mathbf{D}}}
\newcommand{\cmL}{\widehat{\mathbf{L}}}
\newcommand{\cmLsym}{\widehat{\mathbf{L}}_{\mathrm{sym}}}

\newcommand{\vs}{\mathbf{s}}           % edge scores
\newcommand{\vx}{\mathbf{x}}
\newcommand{\vz}{\mathbf{z}}
\newcommand{\vZ}{\mathbf{Z}}

\newcommand{\vy}{\mathbf{y}}

\newcommand{\vh}{\mathbf{h}}
\newcommand{\vf}{\mathbf{f}}

\newcommand{\vp}{\mathbf{p}}
\newcommand{\vq}{\mathbf{q}}
\newcommand{\vone}{\mathbf{1}}

\newcommand{\vchi}{{\bm{\chi}}}          % binary edge-selection vector
\newcommand{\vtheta}{{\bm{\theta}}}
\newcommand{\veta}{{\bm{\eta}}}

\newcommand{\Loss}{\mathcal{L}}                    % objective / loss
\newcommand{\LossHat}{\widehat{\mathcal{L}}}       % learned surrogate loss
\newcommand{\score}{\psi}                          % scoring network psi_theta
\newcommand{\redratio}{r}                          % reduction ratio

\DeclareMathOperator*{\argmax}{arg\,max}
\DeclareMathOperator*{\argmin}{arg\,min}
\DeclareMathOperator{\diag}{diag}

\DeclareMathOperator{\softmax}{softmax}
\DeclareMathOperator{\MLP}{MLP}

\DeclareMathOperator{\FiLM}{FiLM}

\DeclareMathOperator{\Gumbel}{Gumbel}
\DeclareMathOperator{\LeakyReLU}{LeakyReLU}
\DeclareMathOperator{\ReLU}{ReLU}

\newcommand{\pinv}{^{+}}                            % Moore-Penrose pseudoinverse
\newcommand{\transp}{^{\top}}
\newcommand{\norm}[1]{\left\lVert #1 \right\rVert}
\newcommand{\abs}[1]{\left\lvert #1 \right\rvert}
\newcommand{\inner}[2]{\left\langle #1, #2 \right\rangle}

\newcommand{\eqdef}{\coloneqq}

\newcommand{\concat}{\,\Vert\,}                     % feature concatenation

\usepackage{graphicx}
\usepackage{enumitem}
\usepackage{booktabs}
\usepackage{multirow}
\usepackage{subcaption}
\usepackage{float}
\usepackage{placeins}
\usepackage{xcolor}
\usepackage{amsthm}
\usepackage[ruled,vlined,linesnumbered]{algorithm2e}
\SetAlgoNlRelativeSize{0}
\usepackage{tikz}
\usetikzlibrary{arrows.meta,calc,backgrounds,fit,positioning}
\usepackage[hidelinks]{hyperref}
\usepackage{url}
\usepackage[capitalize,noabbrev]{cleveref}

\graphicspath{{figures/}{figures/evaluation/}}

\newtheorem{proposition}{Proposition}

\theoremstyle{remark}

\title{Deep Graph Coarsening: Learning to Contract Edges}

\author{%
Moritz Marsch$^{1}$ \qquad Andreas Bergmeister$^{1}$ \qquad Stefanie Jegelka$^{1,2}$ \\
{\normalfont $^{1}$TU Munich \qquad $^{2}$MIT CSAIL}
}

\date{}
\hypersetup{
  pdftitle={Deep Graph Coarsening: Learning to Contract Edges},
  pdfauthor={Moritz Marsch, Andreas Bergmeister, and Stefanie Jegelka}
}

\begin{document}
\maketitle

\begin{abstract}
Graph coarsening reduces the number of nodes in a graph while preserving the structural properties that downstream tasks rely on.
Classical coarsening methods are fixed algorithms designed heuristically to preserve a particular property of the graph, such as the low end of the Laplacian spectrum. They do not adapt to the graph domain at hand, and targeting a different property requires designing a new heuristic.
We propose to learn the coarsening operator instead, directly from the objective it should optimize.
We demonstrate that this is possible. Our general framework lets a graph neural network assign scores to the edges of a graph, and then contract a maximum-weight forest with a given number of edges. %The learning problem is thus reduced to assigning scores.
To address that the coarsening operation is discrete and non-differentiable, we use a straight-through estimator and smoothen the objective with noise.
We evaluate our method using a Laplacian spectrum-preserving objective.
Across nine graph datasets and three reduction ratios, deterministic inference outperforms the best classical baseline in 18 of 27 settings. Selecting the best of several coarsenings under the objective improves this to 23 of 27 settings and all nine datasets at the highest reduction ratio ($75\%$).
Notably, these include methods explicitly designed for this objective, whereas our method is general.
\end{abstract}

\section{Introduction}
\label{sec:intro}

Graphs are the standard representation of relational data in social networks,
biological systems, recommender systems, and knowledge graphs. They encode dependencies
between entities that independent data points cannot capture, but exploiting this
relational structure comes at a computational cost. Many graph algorithms rely on linear algebra or combinatorial operations that become increasingly expensive as the number of nodes and edges grows.

Graph coarsening reduces this cost by replacing an input graph
$\gG=(\gV,\gE)$ with a smaller graph $\cgG$ whose supernodes aggregate nodes of
$\gG$. Computation can then be performed on $\cgG$ and the results lifted back to
the original graph when needed. For this to work, the smaller graph must preserve
the properties that the computation relies on.

Classical coarsening methods use fixed rules designed for particular graph
properties and cannot adapt their contractions to a graph distribution or preservation
objective~\citep{KarypisKumar:1998,Ron:2011,LivneBrandt:2012,DorflerBullo:2013,
Loukas:2019}. Previous learned approaches instead optimize weights after the
contractions are fixed, use soft assignments, or learn pooling for a supervised
downstream task~\citep{CaiWangWang:2021,YingYouMorrisRenHamiltonLeskovec:2018,
ma2021otcoarsening,DiehlBrunnerLeKnoll:2019}. To the best of our knowledge, we are
the first to learn the discrete contraction rule itself directly from a structural
preservation objective. The resulting operator assigns every node to exactly one of
a prescribed number of connected contraction sets. \Cref{app:related} gives a
detailed comparison with prior work.

\begin{figure}[t]
  \centering
  \includegraphics[width=0.8\linewidth]{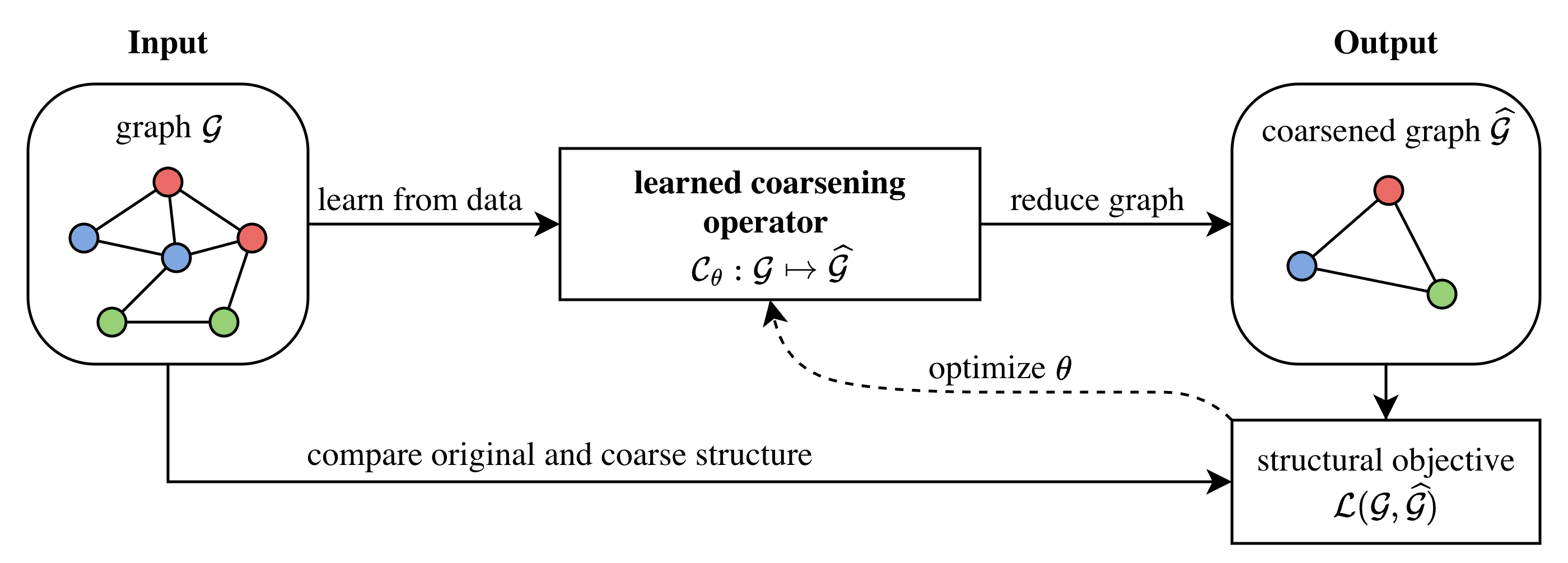}
  \caption{\textbf{Learning a coarsening operator.} Given an input graph $\gG$, the
  goal is to learn an operator $\mathcal C_\vtheta$ that produces a coarsened graph
  $\cgG=\mathcal C_\vtheta(\gG)$. The preservation objective $\Loss(\gG,\cgG)$ compares
  the original and coarsened graph with respect to the property that should be
  preserved. Since the loss is computed from $\gG$ and $\cgG$ alone, no reference
  coarsening or labels are required.}
  \label{fig:overview}
\end{figure}

For graphs drawn from a distribution $\mathcal D$, we parameterize a coarsening
operator $\mathcal C_\vtheta:\gG\mapsto\cgG$ by a graph neural network and learn
\begin{equation}
  \label{eq:intro-param-learning}
  \vtheta^\star
  \in
  \argmin_{\vtheta}
  \E_{\gG\sim\mathcal D}
  \bigl[\Loss(\gG,\mathcal C_\vtheta(\gG))\bigr],
\end{equation}
The loss compares the input and coarse graphs directly, so training is
unsupervised and requires no reference coarsening. Changing $\Loss$ changes the
property that the operator learns to preserve. \Cref{fig:overview} illustrates this
learning problem.

We require the operator to return a prescribed number of supernodes, each formed
from a connected set of original nodes. We construct such an operator using edge
contractions. For a graph with $n$ nodes, contracting a forest with $n-\hat n$
edges gives exactly $\hat n$ supernodes, so we need to learn which edges to
contract. We use a graph neural network to score the edges and a greedy algorithm
to select a maximum weight forest of the required size. The forest construction
enforces connectivity and the target size.

To train the network, we need to pass a gradient through the discrete choice of
forest. Small changes to the edge scores usually leave the selected forest and
the loss unchanged, so the gradient with respect to the scores is zero almost
everywhere. We add noise to the scores to make the loss differentiable
in expectation, and use a straight-through backward pass to approximate the gradient
from the coarsening matrix to the scores. Every forward pass still produces a
discrete coarsening. At inference, we either return the deterministic forest from
the unperturbed scores or select the coarsening with the lowest loss from several perturbed
candidates. We call these modes \emph{deterministic} and \emph{best-of-$K$ inference}.

We evaluate the method on Laplacian spectral preservation. The low end of the
Laplacian spectrum describes connectivity, clusters, and diffusion
behavior~\citep{Luxburg:2007}. This objective also allows direct comparison with
established spectral coarsening methods~\citep{Loukas:2019, jin2020graph,chen2023gwcoarsening}.

\section{Related Work}
\label{app:related}

\paragraph{Classical graph coarsening.}
Heavy edge matching~\citep{KarypisKumar:1998}, algebraic distance~\citep{Ron:2011},
and affinity~\citep{LivneBrandt:2012} choose contractions using fixed measures of
edge strength or similarity. Kron reduction eliminates vertices through a Schur
complement of the Laplacian~\citep{DorflerBullo:2013,ShumanFarajiVandergheynst:2016}.
Local variation chooses contraction sets by minimizing a restricted spectral
variation cost~\citep{Loukas:2019}. These methods use graph structure to make
coarsening decisions, but their rules are not learned from a graph distribution.

\paragraph{Learning graph coarsening.}
GOREN~\citep{CaiWangWang:2021} learns coarse edge weights after a classical
algorithm has fixed the aggregation. We instead learn edge scores that
determine the contraction sets themselves. OTCoarsening~\citep{ma2021otcoarsening}
also learns coarsening without labels. It selects coarse nodes and learns weighted
aggregation using an optimal transport objective. Our operator partitions the
original nodes through edge contractions, so each node belongs to exactly one
connected contraction set.

\paragraph{Graph pooling and edge contraction.}
Graph pooling often learns graph reduction as part of a supervised
GNN~\citep{WangHouShengZhaoLiuHuangWang:2024}. DiffPool learns dense soft
assignments~\citep{YingYouMorrisRenHamiltonLeskovec:2018}, which do not enforce
connected contraction sets. EdgePool learns edge scores and greedily contracts a
matching~\citep{DiehlBrunnerLeKnoll:2019}. It trains the scores by multiplying them
into the pooled node features. We evaluate a preservation loss on the resulting
coarse graph and use a surrogate backward pass through the discrete partition.
Selecting a forest also lets us prescribe the number of supernodes directly,
rather than letting the size of a matching determine the reduction at each layer.

\paragraph{Learning through discrete decisions.}
Straight-through estimators use a hard forward computation and substitute a
surrogate derivative in the backward pass~\citep{Bengio2013EstimatingOP,Yin2019UnderstandingSE}.
Our training rule combines this approach with perturbed edge scores.
Perturbation makes the expected loss differentiable~\citep{berthet2020perturbed},
while soft top-$k$ selection~\citep{Pltz2018NeuralNN,Xie2019ReparameterizableSS}
with Gumbel noise~\citep{Jang2016CategoricalRW} supplies one part of our backward
surrogate. We also evaluate an alternative that learns a differentiable model of
the coarsening loss and uses its gradients to train the scorer~\citep{Mandi:2023}.

\section{Coarsening Operators}
\label{sec:background}

We consider undirected, connected, simple graphs $\gG=(\gV,\gE)$ with $n=\abs{\gV}$
nodes, $m=\abs{\gE}$ edges, adjacency matrix $\mA$, and degree matrix
$\mD=\operatorname{diag}(\mA\mathbf{1})$. The graph Laplacian is
$\mL=\mD-\mA$.

\paragraph{Coarsening representation.}
A coarsening partitions $\gV$ into $\hat n$ nonempty \emph{contraction sets}
$\gC_1,\dots,\gC_{\hat n}$, each collapsed to a supernode of a coarse graph
$\cgG=(\cgV,\cgE)$. Its edges record adjacency between contraction sets: for
$c\neq d$, the coarse edge $\{c,d\}\in\cgE$ exists iff there are nodes
$i\in\gC_c$ and $j\in\gC_d$ with $\{i,j\}\in\gE$. We represent the partition by a
\emph{coarsening matrix} $\mP\in\{0,1\}^{\hat n\times n}$ with $\mP_{ci}=1$ iff node
$i\in\gC_c$. For a requested reduction ratio $\redratio\in(0,1)$, we set
$\hat n=\lfloor(1-\redratio)n\rfloor$ and require $1\le\hat n<n$. The achieved
ratio $1-\hat n/n$ may differ slightly from $\redratio$ because of rounding.
We obtain the coarse Laplacian by Galerkin projection,
\begin{equation}
  \label{eq:galerkin}
  \cmL \;=\; \mP\,\mL\,\mP\transp \;\in\;\R^{\hat n\times\hat n},
\end{equation}
as in spectral graph coarsening~\citep{Loukas:2019}. For this binary $\mP$,
coarse edge weights sum the original edges between contraction sets. We write
the loss as $\Loss(\gG,\mP)\ge0$ because $\mP$ determines the coarse graph.
The loss compares the input and its coarsening, so training needs no reference
coarsenings or labels. \Cref{sec:instantiation} specifies the spectral objective
used in our experiments.

\paragraph{Coarsening by edge contraction.}
We require each contraction set to be connected in the original graph and build
such partitions by
\emph{edge contraction}~\citep{Diestel:2017}. Contracting an edge merges its
two endpoints, and contracting a set of edges $F\subseteq\gE$ merges each connected
component of $(\gV,F)$ into a supernode.

Each selected edge that joins two previously separate components reduces the
number of supernodes by one. Selecting only such edges gives a forest and lets us
control the number of supernodes exactly.

\begin{proposition}[Number of supernodes after forest contraction]
\label{prop:forest}
Let $F\subseteq\gE$ and let the contraction sets be the connected components of
$(\gV,F)$. Contracting $F$ yields exactly $n-\abs{F}$ supernodes, each internally
connected, if and only if $(\gV,F)$ is acyclic. In particular, the coarsenings to
$\hat n$ supernodes obtainable by edge contraction are exactly those induced by
spanning forests $F$ with $\abs{F}=n-\hat n$.
\end{proposition}

The proof is given in \Cref{app:forest-construction}.

By \Cref{prop:forest}, every partition into $\hat n$ connected contraction sets
can be represented by a forest in
\begin{equation}
  \label{eq:forest-family}
  \gForests_{\hat n}\;\eqdef\;\bigl\{\,F\subseteq\gE : (\gV,F)\text{ acyclic},\ \abs{F}=n-\hat n\,\bigr\},
  \qquad F\mapsto\mP_F,
\end{equation}
where $\mP_F$ assigns each node to its connected component in $(\gV,F)$.
Different forests may induce the same partition. Learning the operator amounts to
learning which forest to select from $\gForests_{\hat n}$.

\section{Deep Graph Coarsening}
\label{sec:method}

\begin{figure}[t]
  \centering
  \includegraphics[width=\linewidth]{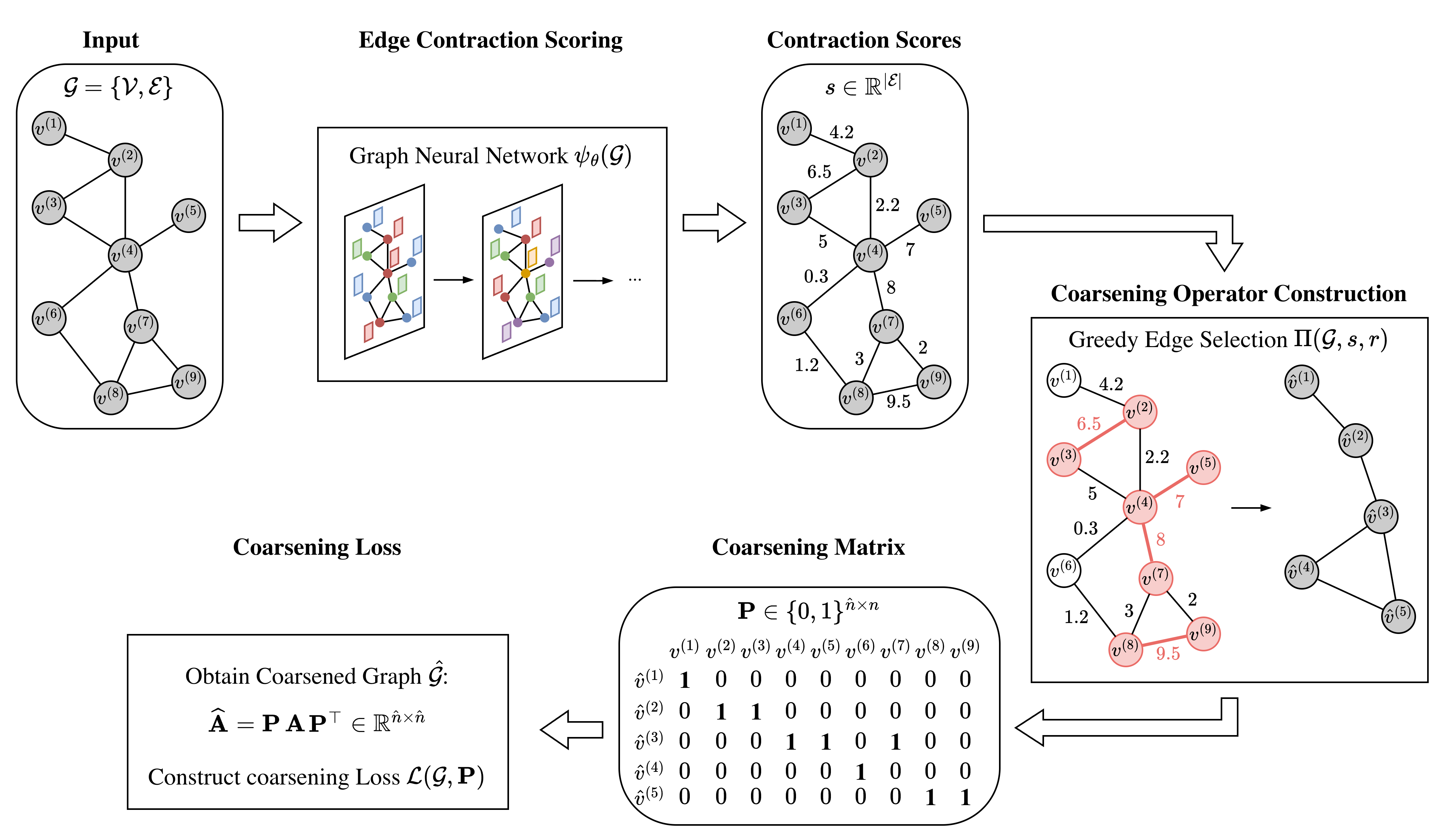}
  \caption{\textbf{Deep graph coarsening pipeline.} The scoring network
  $\score_\vtheta$ assigns contraction scores to the edges, the greedy operator
  $\Pi$ constructs the coarsening matrix from the selected contraction forest,
  and this matrix defines the coarse graph used by the loss.}
  \label{fig:deep-graph-coarsening}
\end{figure}

We represent the operator $\mathcal C_\vtheta$ from \Cref{sec:intro} by its
coarsening matrix $f_\vtheta(\gG)=\mP$. We use a graph neural network to score
the edges and a greedy algorithm to select a maximum weight forest of the required size
(\Cref{sec:scoring,sec:operator}). We train the scores using a loss on the resulting
coarse graph. Score perturbations and a straight-through backward pass provide a
training signal through the discrete forest selection and cluster assignments
(\Cref{sec:learning}). \Cref{fig:deep-graph-coarsening} summarizes the procedure.

\subsection{Scoring network}
\label{sec:scoring}

We compute the edge scores with a standard message passing network
$\score_\vtheta$. Since we do not use node attributes, its structural inputs combine
a local degree profile~\citep{CaiWang:2018} with Laplacian positional
encodings~\citep{Dwivedi2020AGO}. Graph attention layers
\citep{Velickovic2017GraphAN} produce node embeddings, and a symmetric readout
assigns one score to each edge.
We center the edge scores per graph to remove an arbitrary offset without
changing the selected forest. \Cref{app:scoring} gives the architecture and readout
details.

\subsection{Coarsening as a maximum weight forest}
\label{sec:operator}

The scoring network assigns $\vs=\score_\vtheta(\gG)\in\R^{m}$, where a larger $s_e$
favors contracting edge $e$. For a requested reduction ratio
$\redratio$, we aim to retain $\hat n(\redratio)=\lfloor(1-\redratio)n\rfloor$ supernodes.
By \Cref{prop:forest,eq:forest-family}, every connected coarsening with
$\hat n(\redratio)$ supernodes is represented by a forest in
$\gForests_{\hat n(\redratio)}$. We select a forest with maximum total score,
\begin{equation}
  \label{eq:argmax-forest}
  F^\star(\gG,\vs,\redratio)
  \;=\;\argmax_{F\in\gForests_{\hat n(\redratio)}}\ \sum_{e\in F}s_e
  \;=\;\argmax_{F\in\gForests_{\hat n(\redratio)}}\ \inner{\vs}{\vchi_F},
\end{equation}
where $\vchi_F\in\{0,1\}^{m}$ is the indicator of $F$.
The connected components of a forest $F$ define its contraction sets. Under any
fixed ordering of these components, row $c$ of $\mP_F$ indicates which nodes
belong to the $c$th component. The coarsening operator returns this matrix for
the selected forest,
\begin{equation}
  \label{eq:pi-matrix}
  \Pi(\gG,\vs,\redratio)
  \;=\;\mP_{F^\star(\gG,\vs,\redratio)}
  \;\in\;\{0,1\}^{\hat n(\redratio)\times n}.
\end{equation}
The reduction ratio fixes the number of supernodes, and the scores determine
which nodes are merged. \Cref{alg:greedy} solves the forest selection problem exactly.

\begin{proposition}[Greedy optimality]
\label{prop:greedy}
For any scores $\vs\in\R^m$ and integer $1\le\hat n<n$, the forest selected by
\Cref{alg:greedy} lies in $\gForests_{\hat n}$ and maximizes $\inner{\vs}{\vchi_F}$ over
$\gForests_{\hat n}$.
\end{proposition}

The proof and complete pseudocode are given in
\Cref{app:forest-construction}.

After sorting edges by score, \Cref{alg:greedy} uses union--find to select the
forest and constructs its coarsening matrix. The learned operator is
$f_\vtheta(\gG)=\Pi(\gG,\score_\vtheta(\gG),\redratio)$.

Training requires a gradient from the loss on $\mP$ back to the edge scores.
Two discrete operations block this path: selecting the forest indicator $\vchi$
and converting its connected components into $\mP$. The resulting map from
scores to $\mP$ is piecewise constant, so the loss gradient with respect to the
scores is zero almost everywhere. We perturb the scores to obtain a smooth
expected loss and use a straight-through estimator to pass a training signal
through both discrete operations.

\subsection{Training with perturbed scores}
\label{sec:smoothing}
\label{sec:learning}

We draw noise from a distribution $\mu$ on $\R^m$ and perturb the scores before
applying the same discrete operator,
\begin{equation}
  \label{eq:perturb-map}
  \Pi(\gG,\vs+\varepsilon\vZ,\redratio)
  =
  \mP_{\argmax_{F\in\gForests_{\hat n(\redratio)}}
  \inner{\vs+\varepsilon\vZ}{\vchi_F}},
  \qquad
  \vZ\sim\mu.
\end{equation}
Every noise sample still produces a valid coarsening through
\Cref{alg:greedy}. Averaging the resulting loss over perturbations and graphs from the empirical
training distribution $\mathcal D$ gives the objective
\begin{equation}
  \label{eq:smoothed}
  J(\vtheta)
  =
  \E_{\gG\sim\mathcal D}
  \E_{\vZ\sim\mu}
  \left[
    \Loss\left(
      \gG,
      \Pi(\gG,\score_\vtheta(\gG)+\varepsilon\vZ,\redratio)
    \right)
  \right].
\end{equation}
Setting $\varepsilon=0$ recovers the deterministic operator. For
$\varepsilon>0$, the following result shows that the expected loss is
differentiable with respect to the scores.

\begin{proposition}[Smoothing]
\label{prop:smooth}
Fix $\gG$ and assume that $\Loss$ is finite on every admissible coarsening. Let $\mu$ be a distribution on $\R^m$ with positive $C^1$ density
$p_\mu$ and $\nabla p_\mu\in L^1(\R^m)$, let $\vZ\sim\mu$, and let
$\varepsilon>0$. Then
\[
J_\varepsilon(\vs)
=
\E_{\vZ\sim\mu}
\left[
  \Loss\bigl(
    \gG,
    \Pi(\gG,\vs+\varepsilon\vZ,\redratio)
  \bigr)
\right]
\]
is differentiable in $\vs$.
\end{proposition}

\begin{proof}
See \Cref{app:proof-smooth}.
\end{proof}

For training, we use a straight-through estimator~\citep{Bengio2013EstimatingOP}.
We differentiate the loss with respect to the sampled coarsening matrix $\mP$
(\Cref{sec:instantiation,app:losses}) and pass this signal back to the edge scores
using approximate backward steps through the two discrete operations. The
expected straight-through update need not equal the gradient of the smoothed
objective. \Cref{app:proof-smooth} derives the exact gradient and explains this
distinction.

In each training forward pass, we sample
$\vZ\sim\Gumbel(0,1)^m$, construct
\begin{equation*}
  \mP=\Pi(\gG,\vs+\varepsilon\vZ,\redratio),
\end{equation*}
and evaluate $\Loss(\gG,\mP)$.

\paragraph{Straight-through estimator.}
The discrete operator consists of two maps. The selection map
$\vs\mapsto\vchi$ chooses a forest indicator through
\Cref{eq:argmax-forest}, while the grouping map
$\vchi\mapsto\mP$ converts the connected components of that forest into cluster
assignments. The backward pass traverses these maps in reverse and replaces
their missing derivatives separately.

First, the projection surrogate approximates the backward pass through the
grouping map. Let
\begin{equation*}
  \mU=\frac{\partial\Loss}{\partial\mP},
  \qquad
  \rho_i=\norm{\mU_{:,i}}_2,
  \qquad
  q_{\{i,j\}}=\rho_i+\rho_j.
\end{equation*}
The column $\mU_{:,i}$ records the sensitivity of the loss to the cluster
assignment of node $i$. Its norm gives a scalar signal that is independent of
the arbitrary ordering of the supernodes. Since contracting an edge
$\{i,j\}$ directly affects the assignments of both endpoints,
$q_{\{i,j\}}$ provides a local surrogate for the sensitivity of selecting that
edge. We normalize this signal by its graphwise mean,
\begin{equation}
  \label{eq:grouping-surrogate}
  \tilde{\vq}
  =
  \frac{\vq}
  {\frac{1}{m}\sum_{e'\in\gE}q_{e'}+\delta}
  \;\approx\;
  \frac{\partial\Loss}{\partial\vchi},
\end{equation}
where $\delta>0$ is a small numerical constant. Taking norms discards gradient
direction, so this is a heuristic signal rather than the derivative of component
assignment. Both the base estimator and the optional forest mask use it.

Second, the selection surrogate approximates the missing derivative
$\partial\vchi/\partial\vs$ of the forest selection in
\Cref{eq:argmax-forest} through a differentiable top-$k$
relaxation for sampling without
replacement~\citep{Pltz2018NeuralNN,Xie2019ReparameterizableSS}. Let $k=n-\hat n(\redratio)$ and initialize
$\bm\alpha^{(1)}=\vs+\varepsilon\vZ$. With Gumbel
perturbations, this yields a Gumbel--Softmax
relaxation~\citep{Jang2016CategoricalRW} with $k$ differentiable selections,
\begin{equation}
  \label{eq:gumbel-topk}
  \vp^{(t)}
  =
  \softmax(\bm\alpha^{(t)}/\tau),
  \qquad
  \bm\alpha^{(t+1)}
  =
  \bm\alpha^{(t)}+\log(1-\vp^{(t)}),
  \qquad
  \tilde{\vchi}
  =
  \sum_{t=1}^{k}\vp^{(t)}.
\end{equation}
The relaxed vector $\tilde{\vchi}$ does not enforce acyclicity. We use it only in
the backward pass, while the forward pass still selects a forest. Combining the
grouping and selection surrogates gives
\begin{equation}
  \label{eq:ste-gradient-main}
  \frac{\partial\Loss}{\partial\vs}
  \approx
  \left(
    \frac{\partial\tilde{\vchi}}{\partial\vs}
  \right)^\top
  \tilde{\vq}.
\end{equation}
The temperature $\tau$ controls the sharpness of the relaxation. Setting
$\varepsilon=0$ removes the perturbation and gives the deterministic softmax
relaxation used in the corresponding ablation. Positive $\varepsilon$ gives
the Gumbel--Softmax top-$k$ relaxation used by our base estimator
(\Cref{app:ste}).

\paragraph{Forest mask.}
At high reduction ratios, the dense top-$k$ relaxation can assign gradient to edges
that the greedy solver rejects because they would create cycles. We therefore optionally
restrict the backward signal to the selected forest:
\begin{equation}
  \label{eq:forest-masked-main}
  \frac{\partial\Loss}{\partial\vs}
  \;\approx\;
  \vchi\odot\tilde{\vq}.
\end{equation}
This replaces the relaxed selection Jacobian by $\operatorname{diag}(\vchi)$.
The forward pass and grouping surrogate are unchanged, while the backward signal
is restricted to selected edges. We evaluate this heuristic at high reduction
ratios in \Cref{sec:exp-forest-mask}.

\subsection{Inference}
\label{sec:inference}

At inference, setting $\varepsilon=0$ yields the maximum weight forest from
\Cref{eq:argmax-forest}, hence one coarsening per graph. We call this
\emph{deterministic inference}. With $\varepsilon>0$, we instead generate $K$
perturbed candidates using \Cref{eq:perturb-map}, include the deterministic forest,
and select the candidate with the smallest selection loss. We distinguish
\emph{best-of-$K$ inference (training loss)}, which selects by the loss used for
training, from \emph{best-of-$K$ inference (evaluation metric)}, which selects by
the metric used for evaluation. In our experiments, these are the quadratic loss
and eigenerror, respectively (\Cref{sec:instantiation}). In both modes, $K$ counts
the perturbed candidates, and the deterministic candidate is included in addition.

Including the deterministic candidate guarantees that selection is no worse
under the selection loss than deterministic inference. Adding candidates to an
existing set can only decrease or preserve its minimum loss. These guarantees
need not hold for a different evaluation metric.

\paragraph{Computational complexity.}
With node features available, a fixed network architecture, and a sparse
coarsening matrix, edge scoring costs $O(n+m)$. Constructing the maximum weight forest requires
$O(m\log m)$ for sorting, followed by $O(m\alpha(n)+n)$ for union--find and
cluster construction. A deterministic coarsening therefore costs
$O(n+m\log m)$, independently of the objective $\Loss$. Training, sampled
inference, and feature preprocessing are analyzed in \Cref{app:complexity}.

\paragraph{Learned loss model.}
One alternative is to predict the true coarsening loss from the edge scores with a
differentiable network and train the scorer through this surrogate. In our experiments,
its gradients do not reliably improve the scorer. The model, alternating training
scheme, and results are given in \Cref{app:so,app:so-results}.

\providecommand{\PaperVTwoDeployableCells}{27}
\providecommand{\PaperVTwoGumbelWins}{24}
\providecommand{\PaperVTwoRandomWins}{27}
\providecommand{\PaperVTwoRandomBestOneTwoEightWins}{26/27}
\providecommand{\PaperVTwoRandomBestOneTwoEightBetter}{1/27}
\providecommand{\PaperVTwoGumbelBestWins}{20}
\providecommand{\PaperVTwoForestMaskBestWins}{3}
\providecommand{\PaperVTwoClassicalBestWins}{3}
\providecommand{\PaperVTwoRandomBestWins}{1}
\providecommand{\PaperVTwoForestMaskBeatsBaseAtHighR}{3}
\providecommand{\PaperVTwoRawBaselineRows}{19629}
\providecommand{\PaperVTwoRawLearnedRows}{6263460}
\providecommand{\PaperVTwoWinsLow}{7/9}
\providecommand{\PaperVTwoMeanGainLow}{12.8\%}
\providecommand{\PaperVTwoMedianGainLow}{18.1\%}
\providecommand{\PaperVTwoSingleWinsLow}{5/9}
\providecommand{\PaperVTwoSingleMeanGainLow}{-9.6\%}
\providecommand{\PaperVTwoSingleMedianGainLow}{2.4\%}
\providecommand{\PaperVTwoRandomBestOneTwoEightWinsLow}{2/9}
\providecommand{\PaperVTwoRandomBestOneTwoEightMedianLow}{1.288}
\providecommand{\PaperVTwoWinsMid}{8/9}
\providecommand{\PaperVTwoMeanGainMid}{37.0\%}
\providecommand{\PaperVTwoMedianGainMid}{41.4\%}
\providecommand{\PaperVTwoSingleWinsMid}{6/9}
\providecommand{\PaperVTwoSingleMeanGainMid}{24.2\%}
\providecommand{\PaperVTwoSingleMedianGainMid}{33.3\%}
\providecommand{\PaperVTwoRandomBestOneTwoEightWinsMid}{6/9}
\providecommand{\PaperVTwoRandomBestOneTwoEightMedianMid}{0.979}
\providecommand{\PaperVTwoWinsHigh}{9/9}
\providecommand{\PaperVTwoMeanGainHigh}{61.3\%}
\providecommand{\PaperVTwoMedianGainHigh}{73.2\%}
\providecommand{\PaperVTwoSingleWinsHigh}{9/9}
\providecommand{\PaperVTwoSingleMeanGainHigh}{52.6\%}
\providecommand{\PaperVTwoSingleMedianGainHigh}{66.4\%}
\providecommand{\PaperVTwoRandomBestOneTwoEightWinsHigh}{9/9}
\providecommand{\PaperVTwoRandomBestOneTwoEightMedianHigh}{0.495}
\providecommand{\PaperVTwoBestOfKInferenceLow}{19.1\%}
\providecommand{\PaperVTwoQuadraticLossSelectionLow}{5.2\%}
\providecommand{\PaperVTwoBestOfKInferenceMid}{16.9\%}
\providecommand{\PaperVTwoQuadraticLossSelectionMid}{5.4\%}
\providecommand{\PaperVTwoBestOfKInferenceHigh}{18.7\%}
\providecommand{\PaperVTwoQuadraticLossSelectionHigh}{4.5\%}

\section{Experiments}
\label{sec:experiments}

We compare the learned operator with classical coarsening methods and GOREN on
Laplacian spectral preservation at the same requested reduction ratios. We also
compare deterministic and best-of-$K$ inference and examine the effect of the
forest mask. Additional experiments evaluate computation time, larger graphs,
eigenspace preservation, and a second preservation objective.

\subsection{Experimental setup}
\label{sec:instantiation}

The smallest Laplacian eigenvalues reflect graph connectivity, and their
eigenvectors are used in spectral clustering~\citep{Luxburg:2007}. We therefore
evaluate preservation of the unnormalized Laplacian spectrum using the relative
\emph{eigenerror}
\begin{equation}
  \label{eq:eigenerror}
  \Loss_{\mathrm{eig}}(\gG,\mP)
  =
  \frac{1}{k}\sum_{i=1}^{k}
  \frac{\abs{\hat\lambda_i-\lambda_i}}{\lambda_i},
\end{equation}
where $\lambda_i$ and $\hat\lambda_i$ are the ordered nonzero eigenvalues of
the original Laplacian $\mL$ and the Galerkin coarse Laplacian
$\cmL=\mP\mL\mP\transp$ from \Cref{eq:galerkin}, respectively. We use $k=10$
unless stated otherwise, which requires at least eleven coarse nodes.

Because eigenerror is not generally differentiable with respect to the
coarsening matrix, we train with the quadratic form loss of
\citet{CaiWangWang:2021}. Let $\vf_i$ be a unit eigenvector associated with
$\lambda_i$. The map $\mP^{\mp}=(\mP\pinv)\transp=\Gamma^{-1}\mP$ averages
signals on the original graph within each contraction set. The loss is
\begin{equation}
  \label{eq:quadratic-loss}
  \Loss_{\mathrm{quad}}(\gG,\mP)
  =
  \frac{1}{k}\sum_{i=1}^{k}
  \left|
    \vf_i\transp\mL\vf_i
    -
    (\mP^{\mp}\vf_i)\transp
    \cmL
    (\mP^{\mp}\vf_i)
  \right|.
\end{equation}
The loss compares the energy of each eigenvector on the original graph with
that of its average on the coarse graph. By the Galerkin identity, the coarse
term also equals the energy on the original graph of
$\mP\transp\mP^{\mp}\vf_i$, the reconstruction that is constant within each
contraction set. The loss provides matrix gradients without differentiating
coarse eigenvalues. We train all final models of our operator with this quadratic loss and
evaluate them by eigenerror. \Cref{app:losses,app:loss-selection} describe the Rayleigh variant
and the validation comparison between the two losses.

We evaluate nine graph families at $\redratio\in\{0.25,0.50,0.75\}$.
For each setting, the \emph{best classical}
baseline is the method with lowest validation eigenerror among six classical
configurations. We also evaluate GOREN~\citep{CaiWangWang:2021}, which learns
coarse edge weights after a classical method fixes the contraction sets. Dataset,
baseline, split, and training details are given in \Cref{app:setup}.
We use validation eigenerror to select the checkpoint, but never train on
eigenerror. Deterministic inference does not compute eigenerror on test graphs.
Best-of-$K$ inference includes the deterministic output and uses eigenerror only
to choose among $K=128$ perturbed candidates at test time. The complete inference
protocol is given in \Cref{app:setup,app:inference-modes}.

We also compare against random contraction, both averaged over draws and
after selecting the lowest-eigenerror forest among 128 draws. The learned
method samples the same number of perturbed forests and also includes its
deterministic forest.
\Cref{app:setup,app:final-benchmark} give the eligibility rule and full results.

\subsection{Spectral preservation}
\label{sec:exp-benchmark}

\begin{figure}[t]
  \centering
  \includegraphics[width=\linewidth]{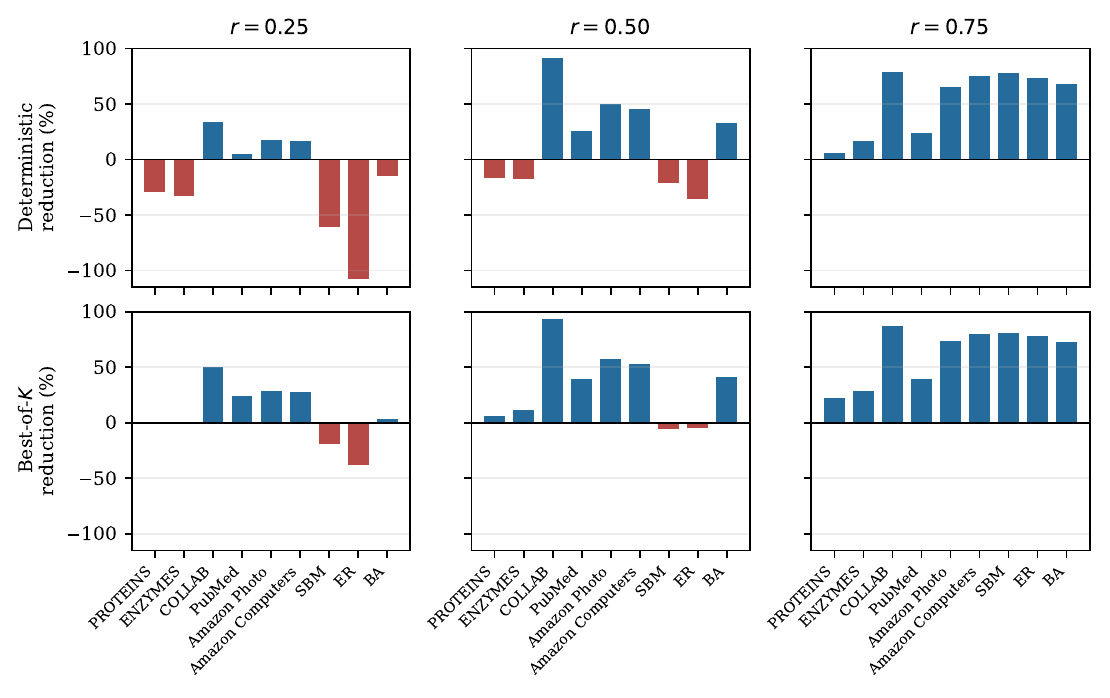}
  \caption{\textbf{Relative spectral improvement over best classical
  coarsening.} Bars show percentage eigenerror reduction relative to the best
  classical method selected on validation. Positive values favor learned
  coarsening. Top: deterministic inference. Bottom: best-of-$K$ inference with
  $K=128$ perturbed forests plus the deterministic forest.}
  \label{fig:exp-main-reduction}
\end{figure}

Across the 27 dataset and reduction settings, deterministic inference has
lower mean test eigenerror than the best classical baseline in 18 settings.
Best-of-$K$ inference improves this to 23 settings and wins on every dataset at
$\redratio=0.75$ (\Cref{fig:exp-main-reduction}). The learned variants in this
benchmark use three training seeds. For best-of-$K$, the median ratio of the seed
standard deviation to the mean is about $5\%$. The improvement is significant in 20 of 27 settings under a
paired $95\%$ bootstrap interval (\Cref{app:final-benchmark}).

Variation Neighborhoods is the strongest baseline on \textsc{SBM}. Its
local spectral criterion performs well when only a few contractions are required:
our result is worse at $\redratio=0.25$, nearly equal at $0.50$, and better at
$0.75$. This suggests that learning becomes more useful when many contraction
choices interact.

\paragraph{Comparison with GOREN.}
In the separate GOREN comparison, both models use the quadratic loss. Our operator under
deterministic inference has lower test eigenerror than GOREN in 16 of 27
settings, including six of nine datasets at both $\redratio=0.50$ and $0.75$.
The comparison separates two components of graph coarsening.
GOREN optimizes coarse edge weights after a classical method has fixed the
contraction sets, whereas our operator learns the contractions themselves. The
majority advantage shows that weight optimization alone does not consistently
compensate for a fixed coarsening structure, and that learning the contraction
decisions is important at moderate and high reduction. However,
the two approaches are complementary: GOREN could also optimize the edge weights
of the coarse graph produced by our operator. The complete results and the comparison
with GOREN's original Rayleigh objective are reported in
\Cref{app:goren-comparison}.

\begin{figure}[t]
  \centering
  \includegraphics[width=\linewidth]{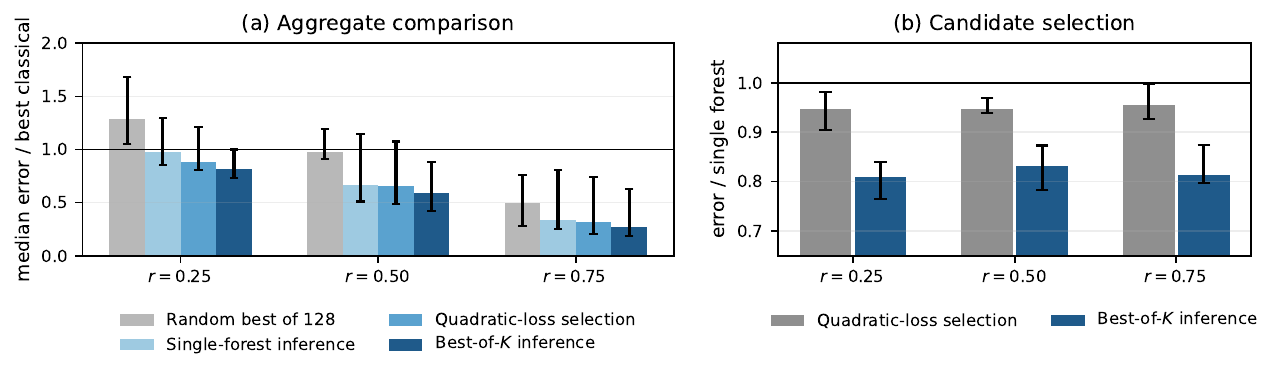}
  \caption{\textbf{Learning and candidate selection.}
  Left: median error relative to the classical method selected on validation, with
  interquartile ranges across datasets. Random best of $128$ also samples 128 forests,
  but generates them without a learned scorer.
  Right: best-of-$K$ inference (training loss) with $K$ selected on
  validation and best-of-$K$ inference (evaluation metric) with $K=128$ perturbed forests plus the
  deterministic forest, both relative to deterministic inference.}
  \label{fig:exp-main-modes}
\end{figure}

\Cref{fig:exp-main-modes} compares the three inference modes with random
candidate search, and measures the improvement from sampling after the scorer has
been trained. Best-of-$K$ inference (evaluation metric) cannot increase eigenerror relative to the
included deterministic candidate. Best-of-$K$ inference (training loss) has no corresponding
guarantee for eigenerror, since it selects by a different loss.

In the inference-mode comparison of \Cref{fig:exp-main-modes},
best-of-$K$ inference (evaluation metric) has lower eigenerror than Random best of $128$ in
\PaperVTwoRandomBestOneTwoEightWins{} settings. The learned scores therefore
improve on random search with the same number of sampled candidates. Sampling also
improves on the scorer's deterministic output. Across datasets, the median relative reductions in eigenerror from best-of-$K$ inference (evaluation metric) are \PaperVTwoBestOfKInferenceLow{},
\PaperVTwoBestOfKInferenceMid{}, and \PaperVTwoBestOfKInferenceHigh{} at the
three reduction ratios. Best-of-$K$ inference (training loss) gives smaller median relative reductions
of \PaperVTwoQuadraticLossSelectionLow{}, \PaperVTwoQuadraticLossSelectionMid{},
and \PaperVTwoQuadraticLossSelectionHigh{}, respectively.
\Cref{app:inference-modes} gives the full comparison.

\begin{figure}[t]
  \centering
  \includegraphics[width=\linewidth]{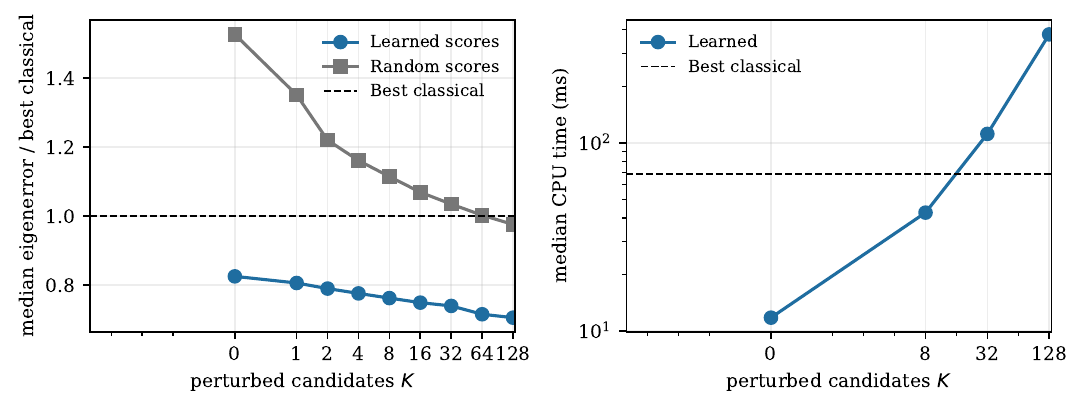}
  \caption{\textbf{Quality and CPU cost as the candidate count increases.}
  Left: median eigenerror relative to the best classical baseline for learned and
  random candidates. Right: measured inference time, including scoring, forest
  construction, and candidate evaluation.}
  \label{fig:exp-inference-tradeoff}
\end{figure}

\paragraph{Candidate count and inference cost.}
Increasing $K$ from 16 to 128 lowers mean eigenerror by a further $7\%$ at the median across settings, while
the number of wins against the best classical baseline increases from 20 to 23
of 27 (\Cref{fig:exp-inference-tradeoff}). On an NVIDIA H100, deterministic
inference takes 7--9 ms per graph and best-of-128 takes 0.2--0.5 s, including the
eigenerror evaluations. On the same CPU as the classical methods, deterministic
inference takes 5--17 ms and is faster in 25 of 27 settings. Best-of-128 costs
about six times as much at the median as classical coarsening including its
spectral preprocessing. Within that time, a median of eight candidates can be evaluated and the learned
method still wins in 19 of 27 settings. \Cref{app:inference-cost} gives the timing
protocol.

\subsection{Effect of the forest mask}
\label{sec:exp-forest-mask}

The forest mask restricts the backward signal to edges in the selected forest.
At $\redratio=0.75$, we compare it with the base estimator, using best-of-$K$ inference (evaluation metric) for both. The mask lowers mean eigenerror on \textsc{Proteins},
\textsc{Enzymes}, and \textsc{Amazon Photo}. The base estimator performs at least
as well on the other six datasets, so we retain it as the default.
\Cref{app:forest-masked-results} gives the complete comparison.

\subsection{Additional analyses}
\label{sec:exp-additional}

The training ablation in \Cref{app:training-rule-ablation} compares updates with
and without score perturbation. Perturbation reduces instability in the plotted
runs, and the forest mask gives a steadier curve at high reduction. The learned
surrogate loss in \Cref{app:so-results} does not reliably improve the scorer under
joint training.

Further experiments examine transfer across reduction ratios, spectral cutoffs,
graph sizes, and datasets (\Cref{app:robustness}), and report eigenerror over a
finer grid of reduction ratios (\Cref{app:unnormalized-lines}). The learned advantage
is less consistent for normalized spectra and downstream clustering
(\Cref{app:normalized,app:clustering}).

Using the official KGC and KGC(A) implementations
\citep{chen2023gwcoarsening}, deterministic and best-of-$K$ inference have lower
eigenerror than the better KGC variant in 19 and 24 of 27 settings, respectively.
KGC optimizes a different Gromov--Wasserstein objective
(\Cref{app:kgc-comparison}). Without retraining, models trained on graphs of about
250 nodes were also evaluated on graphs with 1,000 to 19,717 nodes. At
$\redratio=0.75$, deterministic inference wins in 12 of 15 settings. Coarsening
takes at most 0.21 s per graph on an H100. Across the tested ratios, it is
40--180 times faster than Variation Neighborhoods on CPU and 3--15 times faster on the same CPU
(\Cref{app:scaling}).

Our forest always reaches the prescribed number of supernodes, whereas the
selected classical method retains too many nodes in $26\%$ of cases. Restricting
evaluation to graphs where both methods reach the exact target gives 18 of 27 wins
for deterministic inference and 24 of 27 for best-of-$K$
(\Cref{app:exact-size}).

The same operator was trained to preserve node attributes after replacing
each node's attributes by the mean of its contraction set. It improves on the
spectrally trained model in all 15 dataset and reduction settings
(\Cref{app:attribute-objective}). We also compare principal angles between the first
ten nontrivial fine eigenvectors and the lifted coarse eigenspace. Deterministic
inference is better than random contraction in 22 of 27 settings but better than
the classical baseline selected by eigenerror in only 8
(\Cref{app:eigenspace}).

\section{Conclusion}
\label{sec:conclusion}

We learn a discrete graph coarsening operator directly from a preservation
objective. A graph neural network scores edges for contraction, and a
maximum weight forest gives connected contraction sets with exact control over
the number of supernodes. We train with perturbed scores and a straight-through
estimator, while every forward pass retains the discrete forest construction.

For Laplacian spectral preservation, the learned operator under deterministic
inference has a lower mean eigenerror than the classical baseline selected on
validation in 18 of 27 benchmark settings. Best-of-$K$ inference increases
this to 23 settings, at the cost of evaluating several coarsenings. Training
the same operator for node attribute preservation improves over its spectrally
trained counterpart in every tested setting, supporting the intended objective
adaptivity.

The gains do not extend uniformly to eigenspaces, the normalized spectrum or downstream
clustering. In particular, preserving eigenvalues does not ensure that the
eigenvectors used for clustering are preserved. An open question for future work
is how to train the operator to preserve the relevant eigenspaces and whether
doing so improves downstream clustering.

\subsection*{AI use statement}

We used generative AI tools to support literature retrieval and discovery,
research ideation, the implementation and analysis of experiments, the
development and verification of mathematical proofs, and the drafting and
linguistic revision of parts of the manuscript. The authors reviewed and
revised all AI-assisted text and derivations, tested AI-assisted code, verified
the experimental results, and checked identified references against the
original sources. We take responsibility for the final content of this work,
including text, claims, code, and other artifacts produced with the aid of
generative AI.

\subsection*{Reproducibility statement}

To support reproducibility, the main paper specifies the learned coarsening
operator, its training procedure, and the objectives used for training and
evaluation. The appendix provides complete proofs
(\Cref{app:forest-construction,app:proofs}), implementation details
(\Cref{app:scoring,app:losses,app:ste,app:complexity}), and the full experimental
protocol (\Cref{app:setup}). This includes dataset construction, fixed
train/validation/test splits, baseline implementations, hyperparameters, model
selection, and inference settings. Complete numerical results and additional
evaluations are reported in \Cref{app:final-benchmark}.

The implementation is available at
\url{https://github.com/MoritzMarsch/Deep_Graph_Coarsening}.

\bibliography{references}
\bibliographystyle{plainnat}

\appendix
\clearpage
\raggedbottom

\section*{Appendix}
\addcontentsline{toc}{section}{Appendix}

The appendix provides proofs, implementation details, and the full experimental
results.

\section{Forest construction}
\label{app:forest-construction}

\subsection{Proof of \texorpdfstring{\Cref{prop:forest}}{Proposition 1}}

\begin{proof}
A graph on $n$ nodes with $\abs{F}$ edges has $n-\abs{F}+c$ connected components,
where $c$ is its number of independent cycles; this equals $n-\abs{F}$ iff $c=0$, i.e.\
iff $(\gV,F)$ is a forest. Each component, being connected, is an internally connected
contraction set. Choosing $\abs{F}=n-\hat n$ gives $\hat n$ components.
\end{proof}

\subsection{Greedy construction and proof of
\texorpdfstring{\Cref{prop:greedy}}{Proposition 2}}

\Cref{alg:greedy} gives the complete greedy construction used by the forward
operator.

\begin{algorithm}[H]
\DontPrintSemicolon
\KwIn{graph $\gG=(\gV,\gE)$, edge scores $\vs\in\R^{m}$, target size $\hat n$}
\KwOut{coarsening matrix $\mP$}
$F\gets\emptyset$;\quad initialize the partition $\mathcal U\gets\{\{v\}:v\in\gV\}$\;
\ForEach{edge $e=\{u,v\}$ in decreasing order of $s_e$}{
  \lIf{$\abs{F}=n-\hat n$}{\textbf{break}}
  \If{$\mathrm{Find}_{\mathcal U}(u)\neq\mathrm{Find}_{\mathcal U}(v)$}{
    $F\gets F\cup\{e\}$;\quad $\mathrm{Union}_{\mathcal U}(u,v)$\;
  }
}
Write the final partition as $\mathcal U=\{\gC_1,\dots,\gC_{\hat n}\}$\;
$\mP\gets\mathbf 0\in\{0,1\}^{\hat n\times n}$\;
\For{$c=1,\dots,\hat n$}{
  \ForEach{node $i\in\gC_c$}{
    $\mP_{c i}\gets 1$\;
  }
}
\Return $\mP$\;
\caption{Constructing the coarsening matrix}
\label{alg:greedy}
\end{algorithm}

\begin{proof}[Proof of \Cref{prop:greedy}]
Process the edges in decreasing score and keep each one that joins two different
components, stopping once $n-\hat n$ edges are kept (\Cref{alg:greedy}). This is
Kruskal's algorithm~\citep{kruskal1956shortest} stopped early, and it returns a
maximum weight forest of the target size: at every step the kept set is the
heaviest acyclic set of its size, a standard exchange
argument~\citep{edmonds1971matroids}. Connectivity of $\gG$ guarantees a forest of
size $n-\hat n$ exists.
\end{proof}

\section{Differentiability of the expected loss}
\label{app:proofs}

\subsection{Proof of \texorpdfstring{\Cref{prop:smooth}}{Proposition 3}}
\label{app:proof-smooth}

Fix $\gG$ and $\redratio$. Write the loss as a function of the perturbed score
vector,
\begin{equation*}
  \ell(\vy)=\Loss(\gG,\Pi(\gG,\vy,\redratio)).
\end{equation*}
For fixed $\gG$ and $\redratio$, the admissible forest family
$\gForests_{\hat n(\redratio)}$ is finite. Hence $\Pi$ can return only finitely many
coarsening matrices. By the finite-loss assumption in \Cref{prop:smooth},
$\ell$ is bounded; a fixed tie-breaking rule makes it measurable. Let
$\abs{\ell(\vy)}\le M$ for all $\vy$. Ties in the maximizer may be resolved by any
fixed rule; they occur only on score hyperplanes and therefore have probability zero
under the continuous perturbation density.

With this notation,
\begin{equation*}
  J_\varepsilon(\vs)
  =\E_{\vZ\sim\mu}\bigl[\ell(\vs+\varepsilon\vZ)\bigr]
  =\int_{\R^m}\ell(\vs+\varepsilon\vz)\,p_\mu(\vz)\,d\vz .
\end{equation*}
Substitute $\vy=\vs+\varepsilon\vz$, so
$\vz=(\vy-\vs)/\varepsilon$ and $d\vz=\varepsilon^{-m}d\vy$. Then
\begin{equation}
  \label{eq:appendix-smooth-change}
  J_\varepsilon(\vs)
  =\int_{\R^m}
  \ell(\vy)\,
  \varepsilon^{-m}p_\mu\!\left(\frac{\vy-\vs}{\varepsilon}\right)
  d\vy .
\end{equation}
The dependence on $\vs$ is now only in the shifted density. Since $\ell$ is bounded
and $\nabla p_\mu\in L^1(\R^m)$, the translated density is differentiable in $L^1$,
which justifies differentiating under the integral. For coordinate $j$,
\begin{align*}
  \frac{\partial J_\varepsilon(\vs)}{\partial s_j}
  &=
  \int_{\R^m}
  \ell(\vy)\,
  \frac{\partial}{\partial s_j}
  \left[
  \varepsilon^{-m}p_\mu\!\left(\frac{\vy-\vs}{\varepsilon}\right)
  \right]d\vy\\
  &=
  \int_{\R^m}
  \ell(\vy)\,
  \varepsilon^{-m}
  \sum_{k=1}^m
  \frac{\partial p_\mu}{\partial z_k}\!\left(\frac{\vy-\vs}{\varepsilon}\right)
  \frac{\partial}{\partial s_j}
  \left(\frac{y_k-s_k}{\varepsilon}\right)d\vy\\
  &=
  -\frac{1}{\varepsilon}
  \int_{\R^m}
  \ell(\vy)\,
  \varepsilon^{-m}
  \frac{\partial p_\mu}{\partial z_j}\!\left(\frac{\vy-\vs}{\varepsilon}\right)
  d\vy .
\end{align*}
Because $p_\mu$ is positive, we may write
$\partial p_\mu/\partial z_j=p_\mu\,\partial\log p_\mu/\partial z_j$. Thus
\begin{align*}
  \frac{\partial J_\varepsilon(\vs)}{\partial s_j}
  &=
  \frac{1}{\varepsilon}
  \int_{\R^m}
  \ell(\vy)\,
  \varepsilon^{-m}
  p_\mu\!\left(\frac{\vy-\vs}{\varepsilon}\right)
  \left[
  -\frac{\partial}{\partial z_j}
  \log p_\mu\!\left(\frac{\vy-\vs}{\varepsilon}\right)
  \right]d\vy .
\end{align*}
Substituting back $\vy=\vs+\varepsilon\vz$ gives
\begin{align*}
  \frac{\partial J_\varepsilon(\vs)}{\partial s_j}
  &=
  \frac{1}{\varepsilon}
  \int_{\R^m}
  \ell(\vs+\varepsilon\vz)
  \left[-\frac{\partial}{\partial z_j}\log p_\mu(\vz)\right]
  p_\mu(\vz)\,d\vz\\
  &=
  \frac{1}{\varepsilon}
  \E_{\vZ\sim\mu}\!\left[
  \ell(\vs+\varepsilon\vZ)
  \left(-\frac{\partial}{\partial z_j}\log p_\mu(\vZ)\right)
  \right].
\end{align*}
Stacking the coordinates and using
$\ell(\vs+\varepsilon\vZ)=\Loss(\gG,\Pi(\gG,\vs+\varepsilon\vZ,\redratio))$ gives the
score-function identity
\begin{equation}
  \label{eq:score-fn}
  \nabla_{\vs}J_\varepsilon(\vs)
  =
  \frac{1}{\varepsilon}
  \E_{\vZ\sim\mu}
  \left[
    \Loss\bigl(
      \gG,
      \Pi(\gG,\vs+\varepsilon\vZ,\redratio)
    \bigr)
    \xi(\vZ)
  \right],
  \qquad
  \xi(\vZ)=-\nabla_{\vZ}\log p_\mu(\vZ).
\end{equation}
\hfill$\square$

\paragraph{Relation to the training estimator.}
A Monte Carlo estimate of \Cref{eq:score-fn} would average the sampled loss
multiplied by $\xi(\vZ)/\varepsilon$. Under the assumptions of
\Cref{prop:smooth}, this would be an unbiased gradient estimator. The
straight-through estimator in \Cref{sec:learning} instead uses
$\partial\Loss/\partial\mP$ and approximate backward steps through grouping and
selection. It is not the score-function estimator above, and the proposition
does not establish that its expected update equals
$\nabla_{\vs}J_\varepsilon(\vs)$.

\section{Scoring network architecture}
\label{app:scoring}

The scoring network $\score_\vtheta$ embeds node features, applies graph
attention layers, and predicts one score per edge.

\paragraph{Node features.}
We do not use node attributes. Instead, each node $v$ is described by its local
degree profile~\citep{CaiWang:2018},
\begin{equation}
  \bm{\ell}_v=\big(d_v,\;\min_{u\in\gN(v)}d_u,\;\max_{u\in\gN(v)}d_u,\;\mu_v,\;\sigma_v\big),
\end{equation}
where $\mu_v,\sigma_v$ are the mean and standard deviation of neighbor degrees. We
append the first $k_{\mathrm{PE}}$ nontrivial Laplacian eigenvectors
$\vp_v=(u_1(v),\dots,u_{k_{\mathrm{PE}}}(v))$~\citep{Dwivedi2020AGO} and use
\begin{equation}
  \vx_v=\big[\bm{\ell}_v\concat\vp_v\big].
\end{equation}
A node MLP with LayerNorm and ReLU maps $\vx_v$ to $\vh_v^{(0)}$.

\paragraph{Message passing.}
We use $L$ graph attention layers~\citep{Velickovic2017GraphAN}. With
$\mW^{(l)}$ a linear map and $\mathbf a^{(l)}$ the attention vector,
\begin{equation}
  c^{(l)}_{uv}=\LeakyReLU\!\Big(\mathbf a^{(l)\top}\big[\mW^{(l)}\vh^{(l-1)}_u\concat\mW^{(l)}\vh^{(l-1)}_v\big]\Big),
  \quad
  \alpha^{(l)}_{uv}=\softmax_u\big(c^{(l)}_{uv}\big),
\end{equation}
\begin{equation}
  \vh^{(l)}_v=\ReLU\!\Big(\textstyle\sum_{u\in\gN(v)\cup\{v\}}\alpha^{(l)}_{uv}\,\mW^{(l)}\vh^{(l-1)}_u\Big),
\end{equation}
with $H$ attention heads (concatenated in intermediate layers, averaged in the
last). For each edge $e=\{u,v\}$, the readout is symmetric in its endpoints,
\begin{equation}
  \label{eq:edge-readout}
  \begin{aligned}
    \tilde{s}_e
    &= \MLP\bigl([\,\vh_u+\vh_v \concat \abs{\vh_u-\vh_v}\,]\bigr),\\
    s_e
    &= \tilde{s}_e-\frac{1}{m}\sum_{e'\in\gE}\tilde{s}_{e'}.
  \end{aligned}
\end{equation}
The scores are centered per graph. In the spectral benchmark, the base scorer
also divides the centered scores by their per-graph standard deviation (with
numerical stabilization) before adding any noise. This does not change the
unperturbed ranking.

\section{Spectral objectives}
\label{app:losses}

\paragraph{Coarse Laplacian.}
Given the binary coarsening matrix $\mP$, the coarse Laplacian is
$\cmL=\mP\mL\mP\transp$; for the normalized Laplacian we follow
\citet{CaiWangWang:2021} and use
\[
  \cmLsym=\cmD^{-1/2}\mP\mD^{1/2}\mLsym\mD^{1/2}\mP\transp\cmD^{-1/2},
\]
where $\mD,\cmD$
are the fine and coarse degree matrices. The unnormalized projection is
polynomial in $\mP$; the normalized version is differentiable wherever the coarse
degrees are positive.

For any coarse signal $\hat\vx$,
\[
  \hat\vx\transp\cmL\hat\vx
  =
  (\mP\transp\hat\vx)\transp\mL(\mP\transp\hat\vx),
\]
so the coarse quadratic form is induced by the fine Laplacian.

\paragraph{Losses.}
Let $\vf_1,\dots,\vf_k$ be the fine eigenvectors for the $k$ smallest nonzero
eigenvalues and $\mP^{\mp}=(\mP\pinv)\transp=\Gamma^{-1}\mP$ the map that
averages a fine signal within each cluster. We compare the two Laplacians using
these fixed vectors:
\begin{align}
  \Loss_{\mathrm{quad}}&=\frac1k\sum_{i=1}^k\big\lvert \vf_i\transp\mL\vf_i-(\mP^{\mp}\vf_i)\transp\cmL(\mP^{\mp}\vf_i)\big\rvert,\\
  \Loss_{\mathrm{ray}}&=\frac1k\sum_{i=1}^k\Big\lvert R_\mL(\vf_i)-R_{\cmL_{\mathrm{dw}}}\!\big(\Gamma^{-1/2}\mP\vf_i\big)\Big\rvert,
\end{align}
where $R_\mA(\vx)=\vx\transp\mA\vx/\vx\transp\vx$, $\Gamma=\diag(\abs{\gC_1},\dots,\abs{\gC_{\hat n}})$
holds the cluster sizes, and $\cmL_{\mathrm{dw}}=\Gamma^{-1/2}\cmL\Gamma^{-1/2}$ is
the doubly weighted coarse Laplacian for which
$R_{\cmL_{\mathrm{dw}}}(\hat\vx)=R_\mL(\mP\transp\Gamma^{-1/2}\hat\vx)$
\citep{CaiWangWang:2021}. The quadratic loss compares signal energies; the
Rayleigh loss divides each energy by the squared signal norm and is therefore
invariant to signal scale. The latter is defined only when the projected signal
is nonzero. Normalized Laplacian versions substitute $\mLsym,\cmLsym$ and use the
degree-adjusted averaging map $\cmD^{1/2}\mP^{\mp}\mD^{-1/2}$.
The absolute values admit derivatives away from zero and subgradients at zero.
The eigenerror in \Cref{eq:eigenerror} compares the spectra of $\mL$ and
$\cmL$ and is used for evaluation and best-of-$K$ inference (evaluation
metric), not for training. The doubly weighted operator $\cmL_{\mathrm{dw}}$
is used only in the Rayleigh loss.

\section{Straight-through estimator details}
\label{app:ste}

The training rule used in the paper is a straight-through estimator. Its forward pass
is always the hard greedy coarsening of \Cref{alg:greedy}, run on
$\vs+\varepsilon\vZ$ with $\vZ\sim\Gumbel(0,1)^m$ and $\varepsilon>0$. The backward
pass evaluates the loss gradient at this hard output and supplies surrogate
signals through two discrete maps: \emph{grouping} (forest $\to$ partition) and
\emph{selection} (scores $\to$ forest). For grouping, we convert the matrix
gradient into an edge signal using column norms and normalization. For selection,
the base estimator passes this signal through the Gumbel--Softmax top-$k$
relaxation; the optional forest mask replaces this step. Both variants use the
same grouping signal.

\paragraph{Edge signals from matrix gradients.}
We transfer node sensitivity to edges: with $\mU=\partial\Loss/\partial\mP$ and
$\rho_i=\norm{\mU_{:,i}}_2$, edge $e=\{i,j\}$ gets $q_e=\rho_i+\rho_j$, normalized to
$\tilde q_e=q_e/(\tfrac1m\sum_{e'}q_{e'}+\delta)$ for a small $\delta>0$, so
$\partial\Loss/\partial\vchi\approx\tilde{\vq}$. Taking column norms removes
directional information; this is a heuristic grouping signal, not the derivative
of the connected-component map.

\paragraph{Gumbel--Softmax top-$k$ relaxation.}
We construct a relaxed edge-selection vector by iterated softmax with
suppression~\citep{Pltz2018NeuralNN,Xie2019ReparameterizableSS}: set
$\bm\alpha^{(1)}=\vs+\varepsilon\vZ$ and, for $t=1,\dots,k$ ($k=n-\hat n$),
$\vp^{(t)}=\softmax(\bm\alpha^{(t)}/\tau)$ and
$\bm\alpha^{(t+1)}=\bm\alpha^{(t)}+\log(1-\vp^{(t)})$; then
$\tilde{\vchi}=\sum_{t=1}^k\vp^{(t)}$ and
$\partial\vchi/\partial\vs\approx\partial\tilde{\vchi}/\partial\vs$ (\Cref{alg:relaxed}).
This relaxation does not enforce acyclicity; the hard forward pass does.
With $\varepsilon>0$, it is the relaxation used by the base STE. Setting
$\varepsilon=0$ removes the perturbation and is used only as an ablation without noise.

\paragraph{Forest mask.}
The optional forest mask replaces the relaxed selection Jacobian by
$\diag(\vchi)$, restricting the upstream signal to edges in the selected forest:
\begin{equation}
  \label{eq:st}
  \frac{\partial\Loss}{\partial\vs}\approx\vchi\odot\tilde{\vq},
\end{equation}
This is a coarse gradient~\citep{Yin2019UnderstandingSE}, with zero entries for
excluded edges (\Cref{alg:forest-mask}). The forward pass and Gumbel perturbation
are unchanged.

\begin{algorithm}[h]
\DontPrintSemicolon
\KwIn{graph $\gG$, scores $\vs\in\R^m$, count $k=n-\hat n$, temperature $\tau>0$, noise scale $\varepsilon\ge0$}
sample $\vZ\sim\Gumbel(0,1)^m$;\quad
\textbf{Forward:} run \Cref{alg:greedy} on $\gG$ with scores $\vs+\varepsilon\vZ$ and target $n-k$; return $\mP$ and record the selected forest indicator $\vchi$\;
\textbf{Backward:} $\bm\alpha^{(1)}\gets\vs+\varepsilon\vZ$\;
\For{$t=1$ \KwTo $k$}{$\vp^{(t)}\gets\softmax(\bm\alpha^{(t)}/\tau)$;\quad
\lIf{$t<k$}{$\bm\alpha^{(t+1)}\gets\bm\alpha^{(t)}+\log(1-\vp^{(t)})$}}
$\tilde{\vchi}\gets\sum_{t=1}^k\vp^{(t)}$;\quad
$\partial\vchi/\partial\vs\approx\partial\tilde{\vchi}/\partial\vs$\;
\caption{Straight-through backward with Gumbel--Softmax top-$k$ relaxation
($\varepsilon\!=\!0$: ablation without noise)}
\label{alg:relaxed}
\end{algorithm}

\begin{algorithm}[h]
\DontPrintSemicolon
\KwIn{graph $\gG$, scores $\vs\in\R^m$, count $k=n-\hat n$, noise scale $\varepsilon>0$}
sample $\vZ\sim\Gumbel(0,1)^m$;\quad
\textbf{Forward:} run \Cref{alg:greedy} on $\gG$ with scores $\vs+\varepsilon\vZ$ and target $n-k$; return $\mP$ and record the selected forest indicator $\vchi$\;
\textbf{Backward:} form $\tilde{\vq}$ from $\partial\Loss/\partial\mP$ using \Cref{eq:grouping-surrogate}; set $\partial\Loss/\partial\vs\gets\vchi\odot\tilde{\vq}$\;
\caption{Forest-masked straight-through backward pass}
\label{alg:forest-mask}
\end{algorithm}

\section{Computational complexity}
\label{app:complexity}

We separate the cost of the coarsening operator from objective evaluation and
differentiation. Assuming node features are available, with the fixed architecture
used in all experiments, the scoring network processes every node and edge a constant
number of times and therefore costs $O(n+m)$. The symmetric edge readout and score
centering add $O(m)$ operations.

The hard operator first sorts the $m$ edge scores in $O(m\log m)$ time. The
union--find pass costs $O(m\alpha(n))$, and converting its connected components into
cluster assignments costs $O(n)$. Deterministic inference therefore costs
\begin{equation*}
  O(n+m)+O(m\log m)+O(m\alpha(n)+n)
  =O(n+m\log m).
\end{equation*}
This bound assumes that the partition is stored as cluster labels or as a sparse
coarsening matrix, which has exactly $n$ nonzero entries. Explicitly materializing a
dense $\hat n\times n$ matrix instead requires $O(n\hat n)$ memory and initialization
time.

The hard forward pass used during training has the same complexity. Given the
upstream matrix gradient $\mU=\partial\Loss/\partial\mP$, computing its node norms
and projecting them to the edges costs $O(n\hat n+m)$. The base straight-through
estimator then performs $k=n-\hat n$ relaxed selections over all $m$ edges, which
costs $O(km)$ in the backward pass. The forest mask replaces this relaxation by
an $O(m)$ operation. These bounds describe only the operator-side training cost and
exclude objective evaluation and differentiation.

For sampled inference, we compute the edge scores once. Generating $K$ perturbed
candidates and one deterministic candidate costs
\begin{equation*}
  O\bigl(n+m+(K+1)(n+m\log m)\bigr).
\end{equation*}
If $C_{\Loss}$ is the cost of evaluating the selection objective, selecting the
best candidate additionally requires $(K+1)C_{\Loss}$. Measured inference
times are reported in \Cref{app:inference-cost}.

Finally, the Laplacian positional encodings are a separate feature-preprocessing
cost and are computed once per graph. The current implementation forms a dense
Laplacian and computes its full eigendecomposition before retaining the first
$k_{\mathrm{PE}}$ nontrivial eigenvectors, requiring $O(n^3)$ time and $O(n^2)$
memory. A partial sparse eigensolver can instead compute the required
$k_{\mathrm{PE}}+1$ smallest eigenvectors. If $q$ Krylov vectors are needed, this
requires $O(qm+nq^2)$ time and $O(m+nq)$ memory. When $q=O(k_{\mathrm{PE}})$, this
becomes $O(k_{\mathrm{PE}}m+n k_{\mathrm{PE}}^2)$ time and
$O(m+n k_{\mathrm{PE}})$ memory. These preprocessing costs are not included in the
core operator bounds above. For the larger-graph experiment in
\Cref{app:scaling}, we compute only the first $k_{\mathrm{PE}}=10$ eigenvectors
with this sparse solver. The spectral classical methods in that comparison require
the same eigenvectors, so this preprocessing is reported separately from coarsening
time.

\section{Effect of score perturbations and the forest mask}
\label{app:training-rule-ablation}

\begin{figure}[h]
  \centering
  \includegraphics[width=0.85\textwidth]{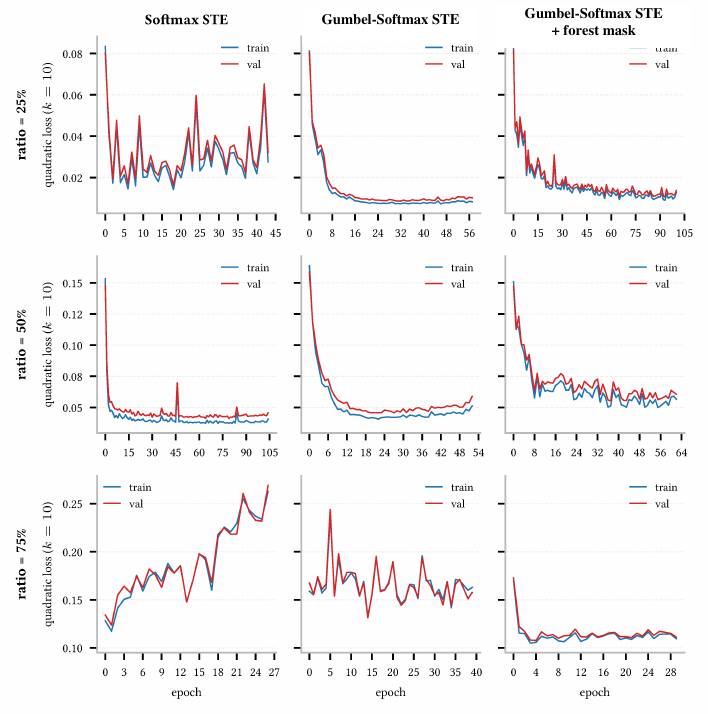}
  \caption{Effect of score perturbations and the forest mask on \textsc{Proteins} with the quadratic
  loss; rows are reduction ratios. ``Softmax STE'' removes perturbation,
  ``Gumbel--Softmax STE'' is the base estimator, and ``Gumbel--Softmax STE + forest
  mask'' restricts the backward signal to the selected forest. Perturbation
  reduces instability, and the forest mask gives steadier curves at high reduction.}
  \label{fig:estimators}
\end{figure}

\Cref{fig:estimators} compares three variants of the training rule on
\textsc{Proteins}. The left column removes the perturbation ($\varepsilon=0$)
but keeps the hard greedy forward pass and top-$k$ backward relaxation. The
resulting score-to-loss map,
$J_0(\vs)=\Loss(\gG,\Pi(\gG,\vs,\redratio))$, is piecewise constant.
Without perturbation, the displayed runs become unstable at
$\redratio\in\{0.25,0.75\}$.

The center column adds Gumbel perturbations. These define the smoothed expected
loss in \Cref{prop:smooth}; training uses the heuristic backward rule described
in \Cref{app:ste}. Perturbation reduces the instability in these runs, but substantial oscillations
remain at $\redratio=0.75$. The right column adds the forest mask from
\Cref{eq:forest-masked-main}, giving steadier curves at this ratio.

\section{Learned loss model}
\label{app:so}

In this alternative, we keep the discrete operator unchanged and train a
differentiable network $\LossHat_\veta(\gG,\vs,\redratio)$ to predict
$\Loss(\gG,\Pi(\gG,\vs,\redratio))$ from the edge scores. We fit the loss network
to evaluations of the true coarsening loss and update the scoring network by
minimizing $\LossHat_\veta(\gG,\score_\vtheta(\gG),\redratio)$.
Updates to $\vtheta$ change the score distribution on which the loss network is
trained, so we fit the two networks alternately.

\paragraph{Architecture.}
We embed node features $\vx_v$ and edge scores $s_e$ with separate MLPs and
condition these embeddings on the reduction ratio through FiLM~\citep{PerezFiLM:2017}:
\[
  \FiLM(\vz,\redratio)=\vz\odot(\vone+\bm\gamma(\redratio))+\bm\beta(\redratio),
\]
with $\bm\gamma,\bm\beta$ from a small SiLU network of $\redratio$. Message passing
uses attention that includes edge features in the logits, a residual with learned
scale, LayerNorm, and SiLU, with FiLM injected after each
layer. A Jumping Knowledge readout~\citep{Xu2018RepresentationLO} concatenates
mean and max pooled states from all layers~\citep{Corso2020PrincipalNA}, is
conditioned by FiLM once more, and an MLP with a softplus output produces the
nonnegative predicted loss.

\paragraph{Training.}
We first pretrain the loss network for $T_{\mathrm{pre}}$ epochs, keeping the
scoring network fixed and fitting the true loss with a Huber
objective~\citep{Huber1964RobustEO}. We then alternate $K_{\mathrm{loss}}$ loss
network updates with $K_{\mathrm{score}}$ scoring network updates
(\Cref{alg:so}). We update the scorer by differentiating the \emph{predicted}
loss, never the true loss.

\begin{algorithm}[h]
\DontPrintSemicolon
\KwIn{data $\gD$, params $\vtheta,\veta$, pretrain epochs $T_{\mathrm{pre}}$, epochs $T$, schedule $K_{\mathrm{loss}},K_{\mathrm{score}}$}
\For{$t=1$ \KwTo $T_{\mathrm{pre}}$}{
  \ForEach{batch $\mathcal B$}{freeze $\vtheta$; $\vs\gets\score_\vtheta(\mathcal B)$;
  $y\gets\Loss(\mathcal B,\Pi(\mathcal B,\vs,\redratio))$;
  $\hat y\gets\LossHat_\veta(\mathcal B,\vs,\redratio)$;
  update $\veta$ on $\mathrm{Huber}(\hat y,y)$\;}}
\For{$t=1$ \KwTo $T$}{
  $c\gets0$\;
  \ForEach{batch $\mathcal B$}{
    \eIf{$c<K_{\mathrm{loss}}$}{freeze $\vtheta$; $\vs\gets\score_\vtheta(\mathcal B)$; update $\veta$ on $\mathrm{Huber}(\LossHat_\veta(\mathcal B,\vs,\redratio),\Loss(\mathcal B,\Pi(\mathcal B,\vs,\redratio)))$\;}
    {freeze $\veta$; update $\vtheta$ on $\LossHat_\veta(\mathcal B,\score_\vtheta(\mathcal B),\redratio)$\;}
    $c\gets(c+1)\bmod(K_{\mathrm{loss}}+K_{\mathrm{score}})$\;}}
\caption{Training with a learned loss model}
\label{alg:so}
\end{algorithm}

\section{Results with the learned loss model}
\label{app:so-results}

\begin{figure}[h]
  \centering
  \includegraphics[width=0.95\textwidth]{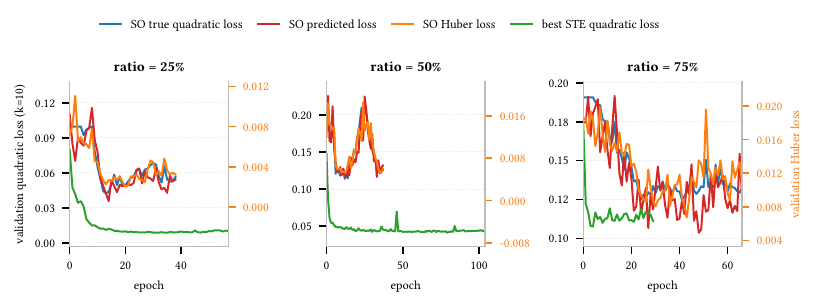}
  \caption{Predicted and true coarsening loss for the surrogate objective
  approach. The fit varies across runs, and joint training does not reliably
  reduce the true loss.}
  \label{fig:so}
\end{figure}

The best schedule we found ($K_{\mathrm{loss}}{:}K_{\mathrm{score}}=1{:}2$,
$T_{\mathrm{pre}}\approx5$) did not reliably reduce the true coarsening loss.
\Cref{fig:so} shows that the loss network's predictions can track the true loss
in some runs, but the fit varies across reduction ratios and training stages.
During joint training, reducing the predicted loss does not consistently reduce
the true loss. These results suggest that prediction accuracy alone is
insufficient to obtain useful gradients with respect to the scores; they do not
isolate whether the failure comes from approximation error, distribution shift,
or the learned gradients.

\section{Experimental setup}
\label{app:setup}

\paragraph{Datasets.}
\Cref{tab:datasets} summarizes the test split of the final benchmark. All graphs are
made undirected, unweighted, connected, and free of self loops before coarsening. The
benchmark uses fixed train/validation/test splits for all methods. Metric
eligibility is determined by the prescribed target size. Computing ten nonzero
eigenvalues requires at least 11 coarse nodes. Our forest construction reaches
the target size exactly, whereas some classical methods retain more nodes than
requested and can therefore yield an eigenerror even when the prescribed target
has at most ten nodes. To ensure paired comparisons, every method is evaluated on
the common subset satisfying $\hat n(\redratio)>k$. At $\redratio=0.75$, this leaves
15 \textsc{Proteins}, 6 \textsc{Enzymes}, and 32 \textsc{Collab} test graphs. A \textsc{Cora}
run produced valid training graphs but no validation or test graphs under this fixed
sampling protocol, so it is excluded from the aggregate test tables rather than filled
with imputed values. For the Erd\H{o}s--R\'enyi family, we generate 300
connected graphs across five expected-degree regimes and use a fixed split of 210
training, 45 validation, and 45 test graphs.

\begin{table}[h]
  \centering
  \caption{Test set graph statistics for the final benchmark. The benchmark includes
  molecular and collaboration graphs from TU benchmarks~\citep{Morris2020TUDatasetAC},
  \textsc{PubMed} citation subgraphs~\citep{NamataLondonGetoorHuang:2012,YangCohenSalakhutdinov:2016},
  Amazon copurchase subgraphs~\citep{ShchurMummeBojchevskiGunnemann:2018}, and
  synthetic \textsc{SBM}, Erdos--Renyi, and Barabasi--Albert
  graphs~\citep{HollandLaskeyLeinhardt:1983,ErdosRenyi:1959,BarabasiAlbert:1999}.}
  \label{tab:datasets}
  \begin{tabular}{lrrrrr}
\toprule
Dataset & Test graphs & Mean $n$ & Mean $m$ & Mean degree & Degree Gini \\
\midrule
\textsc{Proteins} & 45 & 39.3 & 74.4 & 3.8 & 0.13 \\
\textsc{Enzymes} & 45 & 32.0 & 64.7 & 4.0 & 0.12 \\
\textsc{Collab} & 45 & 68.2 & 1664.8 & 32.8 & 0.23 \\
\textsc{PubMed} & 45 & 250.7 & 298.2 & 2.4 & 0.41 \\
\textsc{Amazon Photo} & 45 & 271.4 & 817.9 & 5.9 & 0.52 \\
\textsc{Amazon Computers} & 45 & 282.0 & 738.9 & 5.1 & 0.48 \\
\textsc{SBM} & 45 & 186.0 & 768.4 & 7.8 & 0.20 \\
\textsc{ER} & 45 & 190.6 & 2187.0 & 21.6 & 0.15 \\
\textsc{BA} & 45 & 189.4 & 1173.7 & 12.7 & 0.32 \\
\bottomrule
\end{tabular}

\end{table}

\paragraph{Baselines and metric.}
Classical baselines use the implementations of \citet{Loukas:2019}. The main
classical comparison selects, on validation, the best method among Heavy
Edge~\citep{KarypisKumar:1998}, Algebraic JC~\citep{Ron:2011}, Affinity
GS~\citep{LivneBrandt:2012}, Variation Edges~\citep{Loukas:2019},
Variation Neighborhoods~\citep{Loukas:2019}, and an unweighted greedy matching
configuration. The last was named \texttt{kron} in the evaluation code, but that
call falls back to matching with constant edge scores rather than computing a
Schur complement. It was not selected in any of the 27 main benchmark settings;
the results are not a comparison with Kron reduction.
Random edge contraction is reported separately. Heavy Edge and Affinity GS are
included in the validation pool but are not selected in any final cell. Quality
is measured by the relative eigenerror in \Cref{eq:eigenerror}, comparing the
$k=10$ smallest nonzero eigenvalues of the fine Laplacian and the Galerkin
coarse Laplacian $\mP\mL\mP\transp$.

\paragraph{Model and training settings.}
The core scoring network uses $5$ attention layers, hidden width $64$, $4$ heads,
LDP and positional encoding inputs, and an edge MLP of widths $(64,32,16)$; training uses Adam at learning
rate $10^{-4}$, batch size $3$, up to $300$ epochs with early stopping (patience
$25$). The relaxation temperature is annealed from $\tau=10$ by $\times0.95$
every $5$ epochs; the perturbation scale of the straight-through estimator is
$\varepsilon=1$ (both chosen in \Cref{app:ablation}). The surrogate objective model uses the schedule of
\Cref{app:so}. The final benchmark uses three training seeds (42, 43, and 44);
reported means aggregate the evaluated graphs and runs.

\section{Results by dataset and reduction ratio}
\label{app:final-benchmark}

\Cref{tab:app-full-deployable} gives all 27 benchmark settings. Learned
entries report the mean and standard deviation over training seeds 42, 43, and
44. The classical baseline has no training seed, so an analogous standard
deviation does not apply.

\begin{table}[H]
  \centering
  \caption{Mean test eigenerror by dataset and reduction ratio. Lower is
  better. Standard deviations for learned variants are over three training seeds.
  The two selection variants include the deterministic candidate. Eigenerror
  selection uses $K=128$ perturbations, and the training loss variant uses $K$
  selected on validation.}
  \label{tab:app-full-deployable}
  \setlength{\tabcolsep}{2pt}
  \renewcommand{\arraystretch}{1.05}
  \resizebox{\linewidth}{!}{\begin{tabular}{llrrrr}
\toprule
Dataset & $r$ & Classical & Deterministic & Training-loss selection & Eigenerror selection \\
\midrule
PROTEINS & 0.25 & 0.330 & 0.427$\pm$0.016 & 0.391$\pm$0.004 & 0.329$\pm$0.006 \\
 & 0.50 & 1.234 & 1.442$\pm$0.060 & 1.354$\pm$0.050 & 1.157$\pm$0.020 \\
 & 0.75 & 5.009 & 4.723$\pm$0.210 & 4.559$\pm$0.122 & 3.886$\pm$0.050 \\
\addlinespace[1pt]
ENZYMES & 0.25 & 0.312 & 0.413$\pm$0.016 & 0.369$\pm$0.003 & 0.309$\pm$0.003 \\
 & 0.50 & 1.159 & 1.362$\pm$0.076 & 1.293$\pm$0.108 & 1.027$\pm$0.021 \\
 & 0.75 & 4.329 & 3.611$\pm$0.115 & 3.971$\pm$0.262 & 3.098$\pm$0.086 \\
\addlinespace[1pt]
COLLAB & 0.25 & 0.077 & 0.051$\pm$0.002 & 0.048$\pm$0.002 & 0.039$\pm$0.001 \\
 & 0.50 & 1.787 & 0.155$\pm$0.004 & 0.141$\pm$0.005 & 0.111$\pm$0.006 \\
 & 0.75 & 2.565 & 0.532$\pm$0.049 & 0.468$\pm$0.012 & 0.333$\pm$0.006 \\
\addlinespace[1pt]
PubMed & 0.25 & 0.242 & 0.231$\pm$0.011 & 0.229$\pm$0.009 & 0.184$\pm$0.004 \\
 & 0.50 & 1.241 & 0.919$\pm$0.252 & 0.876$\pm$0.242 & 0.756$\pm$0.194 \\
 & 0.75 & 4.608 & 3.517$\pm$0.339 & 3.215$\pm$0.231 & 2.795$\pm$0.243 \\
\addlinespace[1pt]
Amazon Photo & 0.25 & 0.037 & 0.031$\pm$0.003 & 0.030$\pm$0.003 & 0.027$\pm$0.001 \\
 & 0.50 & 0.255 & 0.128$\pm$0.009 & 0.124$\pm$0.010 & 0.110$\pm$0.008 \\
 & 0.75 & 2.221 & 0.776$\pm$0.084 & 0.728$\pm$0.069 & 0.594$\pm$0.036 \\
\addlinespace[1pt]
Amazon Computers & 0.25 & 0.059 & 0.049$\pm$0.005 & 0.046$\pm$0.006 & 0.042$\pm$0.004 \\
 & 0.50 & 0.347 & 0.190$\pm$0.021 & 0.180$\pm$0.020 & 0.163$\pm$0.017 \\
 & 0.75 & 2.430 & 0.596$\pm$0.002 & 0.580$\pm$0.018 & 0.494$\pm$0.006 \\
\addlinespace[1pt]
SBM & 0.25 & 0.065 & 0.104$\pm$0.008 & 0.092$\pm$0.003 & 0.077$\pm$0.003 \\
 & 0.50 & 0.163 & 0.198$\pm$0.017 & 0.190$\pm$0.020 & 0.173$\pm$0.013 \\
 & 0.75 & 1.782 & 0.386$\pm$0.021 & 0.383$\pm$0.018 & 0.343$\pm$0.016 \\
\addlinespace[1pt]
ER & 0.25 & 0.028 & 0.059$\pm$0.027 & 0.046$\pm$0.016 & 0.039$\pm$0.011 \\
 & 0.50 & 0.081 & 0.109$\pm$0.005 & 0.093$\pm$0.001 & 0.084$\pm$0.001 \\
 & 0.75 & 0.742 & 0.194$\pm$0.022 & 0.177$\pm$0.021 & 0.163$\pm$0.017 \\
\addlinespace[1pt]
BA & 0.25 & 0.077 & 0.088$\pm$0.010 & 0.085$\pm$0.012 & 0.074$\pm$0.009 \\
 & 0.50 & 0.252 & 0.169$\pm$0.013 & 0.168$\pm$0.010 & 0.149$\pm$0.008 \\
 & 0.75 & 1.042 & 0.331$\pm$0.024 & 0.330$\pm$0.020 & 0.288$\pm$0.012 \\
\bottomrule
\end{tabular}
}
\end{table}

For each dataset and ratio, we pair per-graph errors with the selected
classical baseline and bootstrap graphs within each training seed.
\Cref{tab:app-bootstrap} reports the resulting $95\%$ intervals for relative
eigenerror reduction. The interval is strictly positive in 20 of the 27
best-of-$K$ settings.

\begin{table}[H]
  \centering
  \caption{Paired relative eigenerror reduction and bootstrap $95\%$
  confidence intervals. Positive values favor learned coarsening.}
  \label{tab:app-bootstrap}
  \resizebox{\linewidth}{!}{\begin{tabular}{llrrrr}
\toprule
Dataset & $r$ & Det. gain & 95\% CI & Best-of-$K$ gain & 95\% CI \\
\midrule
PROTEINS & 0.25 & -29.3\% & [-40.7, -18.7] & 0.5\% & [-5.3, 6.5] \\
 & 0.50 & -16.8\% & [-25.8, -8.0] & 6.3\% & [2.2, 10.4] \\
 & 0.75 & 5.7\% & [-9.5, 21.1] & 22.4\% & [12.6, 32.1] \\
\addlinespace[1pt]
ENZYMES & 0.25 & -32.4\% & [-43.8, -21.0] & 1.1\% & [-3.8, 5.9] \\
 & 0.50 & -17.6\% & [-28.9, -6.9] & 11.4\% & [7.3, 15.5] \\
 & 0.75 & 16.6\% & [-10.5, 39.6] & 28.4\% & [6.6, 48.1] \\
\addlinespace[1pt]
COLLAB & 0.25 & 33.7\% & [12.6, 50.1] & 50.0\% & [39.0, 59.0] \\
 & 0.50 & 91.3\% & [71.1, 96.3] & 93.8\% & [80.8, 97.3] \\
 & 0.75 & 79.2\% & [41.5, 91.1] & 87.0\% & [63.4, 94.5] \\
\addlinespace[1pt]
PubMed & 0.25 & 4.7\% & [-3.1, 12.1] & 23.9\% & [18.4, 29.4] \\
 & 0.50 & 25.9\% & [4.6, 42.9] & 39.1\% & [22.5, 52.4] \\
 & 0.75 & 23.7\% & [11.4, 35.6] & 39.3\% & [30.0, 48.5] \\
\addlinespace[1pt]
Amazon Photo & 0.25 & 17.4\% & [-7.4, 36.3] & 28.7\% & [8.1, 44.1] \\
 & 0.50 & 49.9\% & [38.8, 60.4] & 57.0\% & [47.0, 65.9] \\
 & 0.75 & 65.1\% & [54.6, 72.7] & 73.2\% & [67.5, 78.2] \\
\addlinespace[1pt]
Amazon Computers & 0.25 & 17.2\% & [-3.2, 33.9] & 27.6\% & [11.3, 40.4] \\
 & 0.50 & 45.3\% & [31.4, 54.7] & 53.0\% & [41.5, 60.4] \\
 & 0.75 & 75.5\% & [68.0, 82.1] & 79.7\% & [74.5, 84.5] \\
\addlinespace[1pt]
SBM & 0.25 & -60.5\% & [-86.5, -40.6] & -19.2\% & [-34.1, -8.0] \\
 & 0.50 & -21.3\% & [-39.1, -8.0] & -6.0\% & [-19.2, 4.5] \\
 & 0.75 & 78.4\% & [71.8, 83.4] & 80.8\% & [75.1, 85.2] \\
\addlinespace[1pt]
ER & 0.25 & -107.4\% & [-204.7, -31.1] & -37.7\% & [-78.2, -4.6] \\
 & 0.50 & -35.3\% & [-57.8, -17.7] & -4.3\% & [-17.8, 6.6] \\
 & 0.75 & 73.8\% & [64.0, 79.9] & 78.0\% & [70.2, 82.9] \\
\addlinespace[1pt]
BA & 0.25 & -14.5\% & [-32.0, 0.8] & 3.1\% & [-12.5, 16.6] \\
 & 0.50 & 32.9\% & [19.9, 42.2] & 40.9\% & [30.5, 48.7] \\
 & 0.75 & 68.3\% & [63.8, 72.5] & 72.4\% & [68.7, 75.9] \\
\bottomrule
\end{tabular}
}
\end{table}

\subsection{Exact target size comparison}
\label{app:exact-size}

Our forest construction always reaches the requested number of supernodes.
We compare the reached sizes on the 1,100 eligible graph and reduction-ratio
pairs in the main benchmark, counting each graph once per ratio. The selected
classical method retains more nodes than requested on 286 pairs ($26\%$), fewer
nodes on one, and exactly the requested number on 813. On those 813 pairs, we
compare mean test eigenerror within each setting using the same graphs for both
methods and all three learned seeds. Deterministic and best-of-$K$ inference
have lower mean eigenerror in 18 and 24 of the 27 settings, respectively.

\section{Comparison with GOREN}
\label{app:goren-comparison}

These comparisons use the original \textsc{ER} split with three test graphs,
rather than the expanded split used in the main benchmark.

\paragraph{Matched quadratic objective.}
\Cref{tab:goren-quadratic} reports the complete comparison when both methods are
trained with the quadratic loss. Deterministic inference gives lower test
eigenerror than GOREN in 16 of 27 settings, including six of nine datasets at
both $\redratio=0.50$ and $0.75$.

\begin{table}[H]
  \centering
  \caption{\textbf{Comparison with GOREN using the quadratic training loss.}
  Relative test eigenerror reduction (\%) compared with GOREN, using
  deterministic inference. Positive values are bold and indicate lower error
  for our operator. GOREN's classical coarsening method is selected on
  validation data.}
  \label{tab:goren-quadratic}
  \begin{tabular}{lrrr}
\toprule
Dataset & $\redratio=0.25$ & $\redratio=0.50$ & $\redratio=0.75$ \\
\midrule
\textsc{Proteins} & -78.9 & -51.1 & -73.7 \\
\textsc{Enzymes} & -75.6 & -42.2 & -126.2 \\
\textsc{Collab} & \textbf{40.3} & \textbf{89.6} & \textbf{73.2} \\
\textsc{PubMed} & \textbf{5.0} & \textbf{25.3} & -6.0 \\
\textsc{Amazon Photo} & \textbf{19.8} & \textbf{33.3} & \textbf{52.1} \\
\textsc{Amazon Computers} & \textbf{5.6} & \textbf{38.3} & \textbf{64.5} \\
\textsc{SBM} & -144.6 & -61.6 & \textbf{76.3} \\
\textsc{ER} & -1.0 & \textbf{12.4} & \textbf{83.7} \\
\textsc{BA} & -34.8 & \textbf{29.7} & \textbf{72.9} \\
\midrule
Lower eigenerror & 4/9 & 6/9 & 6/9 \\
\bottomrule
\end{tabular}

\end{table}

\paragraph{Original Rayleigh objective.}

\Cref{tab:app-goren-rayleigh} compares our operator with GOREN trained using its
original Rayleigh objective. Our operator remains trained with the quadratic
loss. Deterministic inference gives lower test eigenerror than GOREN in
17 of 27 settings. The win/loss pattern differs from the quadratic-loss comparison
in \Cref{tab:goren-quadratic} only on \textsc{ER} at $\redratio=0.25$, where our
operator also has lower error. GOREN remains better on \textsc{Proteins} and
\textsc{Enzymes} at all three reduction ratios.

\begin{table}[H]
  \centering
  \caption{Relative test eigenerror reduction (\%) compared with GOREN,
  using deterministic inference. GOREN is trained with the Rayleigh objective
  and our operator with the quadratic loss. Positive values are bold and
  indicate lower error for our operator.}
  \label{tab:app-goren-rayleigh}
  \begin{tabular}{lrrr}
\toprule
Dataset & $\redratio=0.25$ & $\redratio=0.50$ & $\redratio=0.75$ \\
\midrule
\textsc{Proteins} & -80.9 & -56.5 & -112.7 \\
\textsc{Enzymes} & -71.0 & -56.5 & -46.6 \\
\textsc{Collab} & \textbf{37.2} & \textbf{90.9} & \textbf{73.9} \\
\textsc{PubMed} & \textbf{5.0} & \textbf{25.3} & -6.0 \\
\textsc{Amazon Photo} & \textbf{16.1} & \textbf{33.1} & \textbf{52.1} \\
\textsc{Amazon Computers} & \textbf{5.4} & \textbf{38.3} & \textbf{64.6} \\
\textsc{SBM} & -145.5 & -59.0 & \textbf{77.1} \\
\textsc{ER} & \textbf{9.0} & \textbf{8.1} & \textbf{83.8} \\
\textsc{BA} & -15.4 & \textbf{29.4} & \textbf{74.0} \\
\midrule
Lower eigenerror & 5/9 & 6/9 & 6/9 \\
\bottomrule
\end{tabular}

\end{table}

\section{Comparison of inference modes}
\label{app:inference-modes}

\begin{figure}[h]
  \centering
  \includegraphics[width=0.58\linewidth]{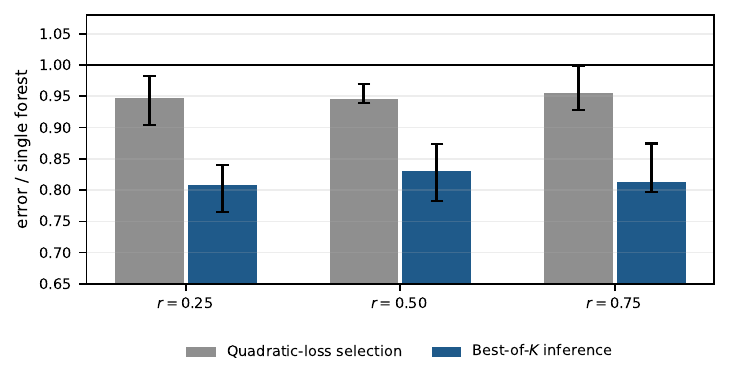}
  \caption{Median test error of sampled inference modes relative to deterministic
  inference. Best-of-$K$ inference (training loss) uses $K$ selected on validation; best-of-$K$ inference (evaluation metric) uses $K=128$ perturbed forests plus the deterministic forest for the
  base STE. Error bars show the interquartile range across datasets.}
  \label{fig:app-inference-modes}
\end{figure}

\Cref{tab:app-inference-modes,fig:app-inference-modes} compare the two sampled
inference rules with deterministic inference. Best-of-$K$ inference (training loss) avoids
computing coarse eigenvalues for candidate selection and improves the
deterministic result in most cells. Best-of-$K$ inference (evaluation metric)
selects by eigenerror and improves the deterministic result in every cell, at the
cost of an eigendecomposition for each candidate. The
number of candidates is selected on validation from
$K\in\{1,2,4,8,16,32,64,128\}$ together with the perturbation scale. For the base STE,
best-of-$K$ inference (evaluation metric) chooses $K=128$ in every final cell; best-of-$K$ inference (training loss)
may choose a smaller $K$ because it evaluates candidates with the training loss rather
than the evaluation objective. The main text comparison also includes
Random best of $128$, which applies the same selection rule based on the objective to random
contraction forests instead of learned score perturbations.

\begin{table}[h]
  \centering
  \caption{Inference mode summary across datasets. Values are relative to the
  output of deterministic inference. The win rate is the fraction of datasets where
  the sampled mode has lower eigenerror than deterministic inference.}
  \label{tab:app-inference-modes}
  \begin{tabular}{llrrrr}
\toprule
$\redratio$ & Mode & Median rel. & Q1 & Q3 & Win rate \\
\midrule
$0.25$ & \shortstack[l]{Best-of-$K$\\(training loss)} & 0.948 & 0.904 & 0.982 & 89\% \\
$0.25$ & \shortstack[l]{Best-of-$K$\\(evaluation metric)} & 0.809 & 0.765 & 0.840 & 100\% \\
$0.50$ & \shortstack[l]{Best-of-$K$\\(training loss)} & 0.946 & 0.939 & 0.970 & 100\% \\
$0.50$ & \shortstack[l]{Best-of-$K$\\(evaluation metric)} & 0.831 & 0.782 & 0.873 & 100\% \\
$0.75$ & \shortstack[l]{Best-of-$K$\\(training loss)} & 0.955 & 0.928 & 0.998 & 78\% \\
$0.75$ & \shortstack[l]{Best-of-$K$\\(evaluation metric)} & 0.813 & 0.796 & 0.874 & 100\% \\
\bottomrule
\end{tabular}

\end{table}

\FloatBarrier

\section{Additional evaluation}

\subsection{Candidate count and inference cost}
\label{app:inference-cost}

We evaluate $K\in\{0,1,2,4,8,16,32,64,128\}$, where $K=0$ denotes
deterministic inference. From $K=16$ to $K=128$, the median relative decrease in
mean eigenerror across settings is $7\%$, and the number of settings with lower error than the best classical
baseline increases from 20 to 23 of 27.

On one NVIDIA H100, deterministic inference takes 7--9 ms per graph and
best-of-128 takes 0.2--0.5 s, including scoring, forest construction, and the
eigenerror evaluation of every candidate. Because the classical implementations
run on CPU, we also measure our method on the same CPU. Deterministic inference
takes 5--17 ms and is faster in 25 of 27 settings. Best-of-128 costs approximately
six times the per-setting classical runtime at the median when that runtime
includes the classical spectral preprocessing. The same budget permits a median
of eight candidates and gives lower eigenerror in 19 of 27 settings. Positional
encoding is computed in advance for the learned model and is not included in these timings.

\subsection{Comparison with KGC}
\label{app:kgc-comparison}

We run the official KGC implementation of
\citet{chen2023gwcoarsening} with its default initialization and KGC(A), initialized
from the classical partition selected on validation. We compare against the better
KGC variant in each setting. Deterministic inference has lower eigenerror in 19 of
27 settings, and best-of-$K$ in 24 of 27. KGC optimizes a Gromov--Wasserstein
criterion rather than our spectral objective, so this is an empirical comparison
between methods with different optimization targets.

\subsection{Scaling to larger graphs}
\label{app:scaling}

Models trained on graphs with roughly 250 nodes are evaluated without
retraining on \textsc{PubMed}, \textsc{Amazon Photo}, \textsc{Amazon Computers},
and \textsc{BA} graphs with 1,000 to 19,717 nodes. At $\redratio=0.75$,
deterministic inference has lower eigenerror than the best classical baseline in
12 of 15 settings. Coarsening takes at most 0.21 s per graph on one NVIDIA H100,
and is 40--180 times faster than Variation Neighborhoods on CPU across the
tested ratios. On the same CPU, our method is 3--15 times faster. These timings exclude the first ten Laplacian
eigenvectors, which are computed with a sparse solver and are also required by the
spectral classical methods.

\subsection{Node attribute preservation}
\label{app:attribute-objective}

For a second objective, each coarse node receives the mean attribute vector
of its contraction set, and the loss measures the mean squared reconstruction error after
lifting these means to the original nodes. Both training variants receive the
standardized node attributes as additional inputs. The model trained with this loss
has lower attribute error than the model trained
for spectral preservation in all 15 dataset and reduction settings.

\subsection{Low-frequency eigenspace preservation}
\label{app:eigenspace}

We measure the root mean square sine of the principal angles between the first
ten nontrivial fine eigenvectors and the lifted coarse eigenspace. Deterministic
inference improves on random contraction in 22 of 27 settings and on the
classical baseline selected by eigenerror in 8. For best-of-$128$ with selection
by eigenerror, these counts are 25 and 10, respectively. These results do not
establish a general improvement in eigenspace preservation.

\section{Effect of the forest mask at high reduction}
\label{app:forest-masked-results}

\begin{figure}[h]
  \centering
  \includegraphics[width=0.95\linewidth]{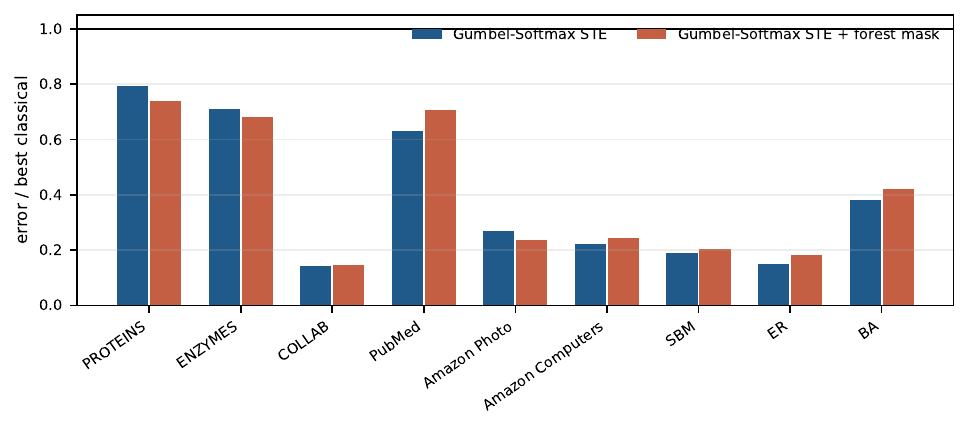}
  \caption{Comparison at high reduction for $\redratio=0.75$. Both learned variants are
  below the classical baseline on every dataset, while the forest mask is
  beneficial only on a subset of graph families.}
  \label{fig:app-forest-masked}
\end{figure}

\Cref{tab:app-forest-masked,fig:app-forest-masked} compare the
Gumbel--Softmax STE and \emph{Gumbel--Softmax STE + forest mask} at
$\redratio=0.75$. The forest mask improves the mean eigenerror on
\PaperVTwoForestMaskBeatsBaseAtHighR{} of nine datasets; the base estimator is at
least as good on the others.

\begin{figure}[H]
  \centering
  \includegraphics[width=0.88\linewidth]{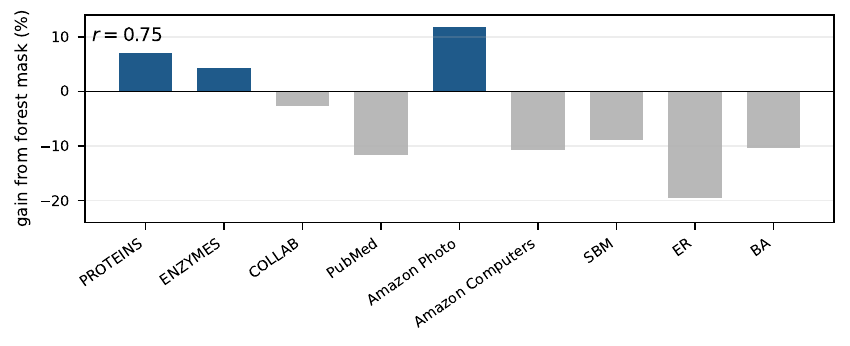}
  \caption{\textbf{Effect of the forest mask at high reduction.}
  Bars show the relative eigenerror reduction of
  \emph{Gumbel--Softmax STE + forest mask} over
  the base best-of-$K$ inference (evaluation metric) mode at $\redratio=0.75$. Positive values mean that the
  forest mask improves the base method.}
  \label{fig:exp-forest-mask-gain}
\end{figure}

\Cref{fig:exp-forest-mask-gain} shows the result by dataset. The
forest-masked variant has the lowest mean eigenerror on
\PaperVTwoForestMaskBestWins{} of nine datasets, namely \textsc{Proteins},
\textsc{Enzymes}, and \textsc{Amazon Photo}.

\begin{table}[h]
  \centering
  \caption{Comparison at high reduction for $\redratio=0.75$. ``Mask gain'' is the
  relative eigenerror reduction of \emph{Gumbel--Softmax STE + forest mask} over the base
  best-of-$K$ inference (evaluation metric) mode, so positive values mean that the forest mask helps.}
  \label{tab:app-forest-masked}
  \resizebox{\linewidth}{!}{\begin{tabular}{lrrrr}
\toprule
Dataset & \shortstack{Best\\classical} & \shortstack{Gumbel--Softmax\\STE} & \shortstack{Gumbel--Softmax STE\\+ forest mask} & Mask gain \\
\midrule
\textsc{Proteins} & 4.955 & 3.935 & 3.662 & 6.9\% \\
\textsc{Enzymes} & 4.329 & 3.081 & 2.950 & 4.2\% \\
\textsc{Collab} & 2.303 & 0.326 & 0.335 & -2.7\% \\
\textsc{PubMed} & 4.608 & 2.908 & 3.247 & -11.7\% \\
\textsc{Amazon Photo} & 2.217 & 0.593 & 0.523 & 11.8\% \\
\textsc{Amazon Computers} & 2.429 & 0.537 & 0.595 & -10.7\% \\
\textsc{SBM} & 1.782 & 0.335 & 0.365 & -9.0\% \\
\textsc{ER} & 1.906 & 0.288 & 0.344 & -19.5\% \\
\textsc{BA} & 0.760 & 0.290 & 0.320 & -10.3\% \\
\bottomrule
\end{tabular}
}
\end{table}

\section{Comparison of training losses}
\label{app:loss-selection}

\Cref{tab:app-loss-selection} compares quadratic and Rayleigh training losses
by validation eigenerror. The results are mixed: the quadratic loss performs
better on \textsc{Collab}, while the Rayleigh loss performs better on
\textsc{Proteins} and \textsc{SBM}. \textsc{Cora} has no finite validation result.
The final benchmark uses the quadratic loss for all learned models.

\begin{table}[h]
  \centering
  \caption{Validation eigenerror with quadratic and Rayleigh training losses. Cora has no finite validation score under
  the fixed split and is therefore excluded from the final aggregate benchmark.}
  \label{tab:app-loss-selection}
  \begin{tabular}{llrrr}
\toprule
Dataset & Loss & Val. error & Std. & Runs \\
\midrule
\textsc{Collab} & quadratic & 0.124 & 0.001 & 3 \\
\textsc{Collab} & rayleigh & 0.135 & 0.005 & 3 \\
\textsc{Cora} & quadratic & -- & -- & 3 \\
\textsc{Cora} & rayleigh & -- & -- & 3 \\
\textsc{Proteins} & quadratic & 1.435 & 0.042 & 3 \\
\textsc{Proteins} & rayleigh & 1.304 & 0.010 & 3 \\
\textsc{SBM} & quadratic & 0.171 & 0.010 & 3 \\
\textsc{SBM} & rayleigh & 0.142 & 0.002 & 3 \\
\bottomrule
\end{tabular}

\end{table}

\clearpage

\section{Temperature and noise scale}
\label{app:ablation}

\begin{figure}[h]
  \centering
  \begin{subfigure}{0.72\textwidth}
    \centering
    \includegraphics[width=\linewidth]{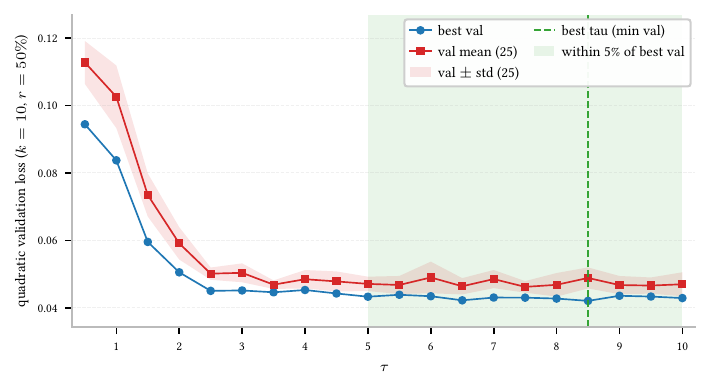}
    \caption{temperature $\tau$}
  \end{subfigure}
  \par\medskip
  \begin{subfigure}{0.72\textwidth}
    \centering
    \includegraphics[width=\linewidth]{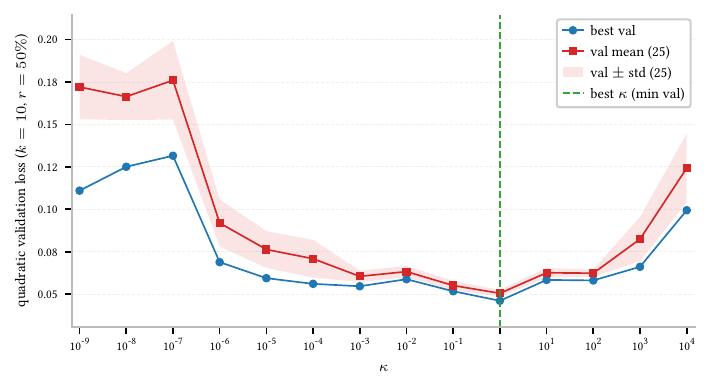}
    \caption{noise scale $\kappa$}
  \end{subfigure}
  \caption{Effect of temperature and noise scale on \textsc{Proteins} ($k=10$, $\redratio=0.5$).}
  \label{fig:ste-params}
\end{figure}

In \Cref{fig:ste-params}, temperatures $\tau\in[5,10]$ give losses within $5\%$
of the best value; we anneal from $\tau=10$. Among the tested perturbation scales,
$\varepsilon=1$ (shown as $\kappa$ in the figure) performs best. Smaller scales
change the ranking less often, while larger scales give the noise more influence
over edge selection.

\section{Transfer across graphs and coarsening settings}
\label{app:robustness}

\Cref{fig:robustness} evaluates transfer using the quadratic loss. Training at
small or moderate reduction ratios and with $k\in\{5,10\}$ transfers well across
the tested ratios and eigenvector counts. The graph-size trend depends on the
reduction ratio and is not monotone at high reduction. A model trained on
\textsc{Proteins} also transfers better to \textsc{Enzymes} than to
\textsc{Collab}; these experiments do not establish which graph properties
explain the difference.

\begin{figure}[p]
  \centering
  \begin{subfigure}{\linewidth}
    \centering
    \includegraphics[width=\linewidth]{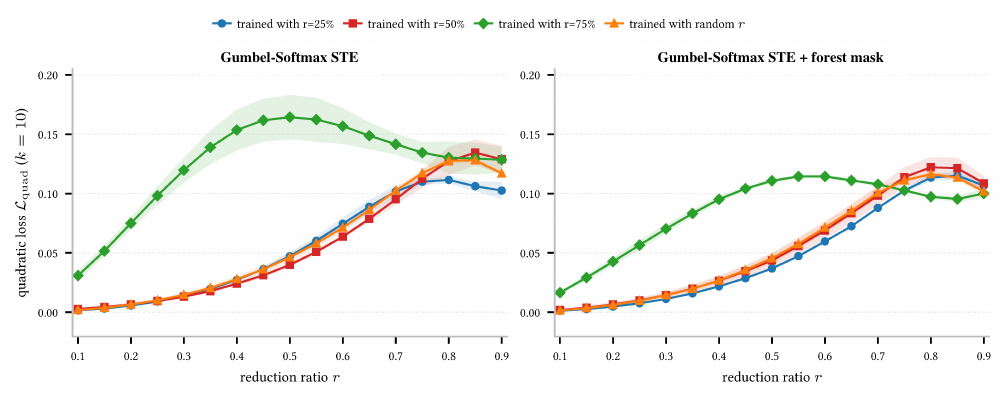}
    \caption{over $\redratio$}
  \end{subfigure}
  \par\medskip
  \begin{subfigure}{\linewidth}
    \centering
    \includegraphics[width=\linewidth]{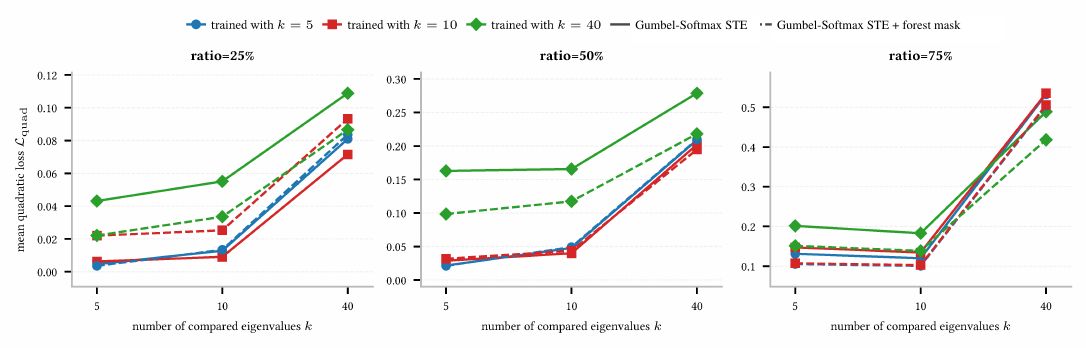}
    \caption{over $k$}
  \end{subfigure}
  \caption{Quadratic loss under changes in reduction ratio, eigenvector count,
  graph size, and dataset. The default is $k=10$, except in the eigenvector-count
  study. Lower is better. Panels (c) and (d) continue on the next page.}
  \label{fig:robustness}
\end{figure}

\begin{figure}[H]\ContinuedFloat
  \centering
  \begin{subfigure}{\linewidth}
    \centering
    \includegraphics[width=\linewidth]{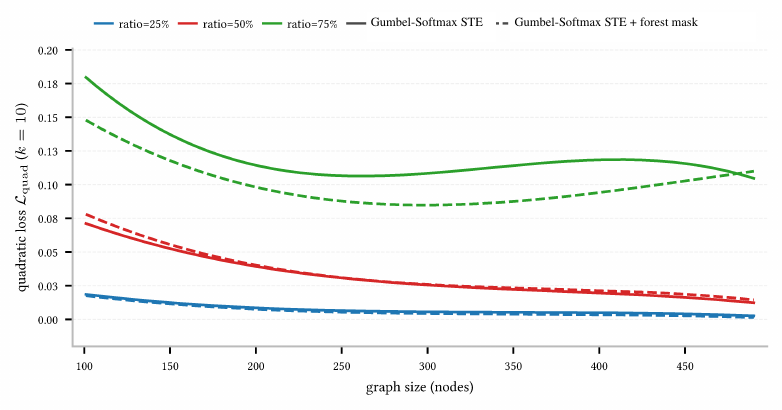}
    \caption{over size}
  \end{subfigure}
  \par\medskip
  \begin{subfigure}{\linewidth}
    \centering
    \includegraphics[width=\linewidth]{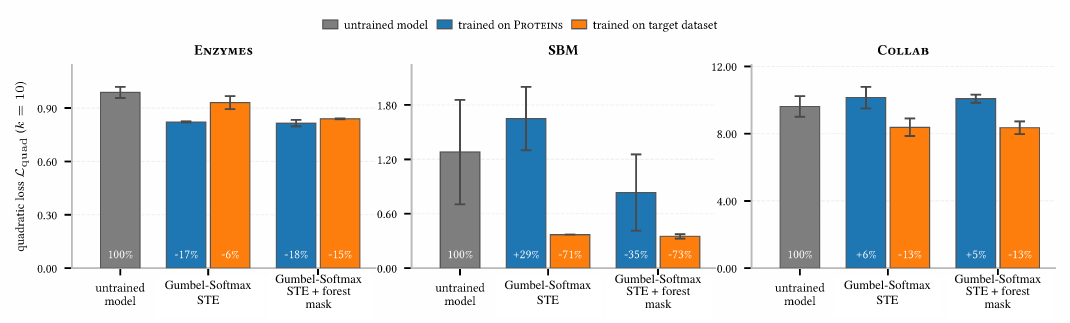}
    \caption{across datasets}
  \end{subfigure}
  \caption[]{Quadratic loss under changes in graph size and dataset
  (continued). Lower is better.}
\end{figure}

\FloatBarrier

\section{Unnormalized spectrum}
\label{app:unnormalized-lines}

\begin{figure}[H]
  \centering
  \begin{subfigure}{0.49\textwidth}\includegraphics[width=\linewidth]{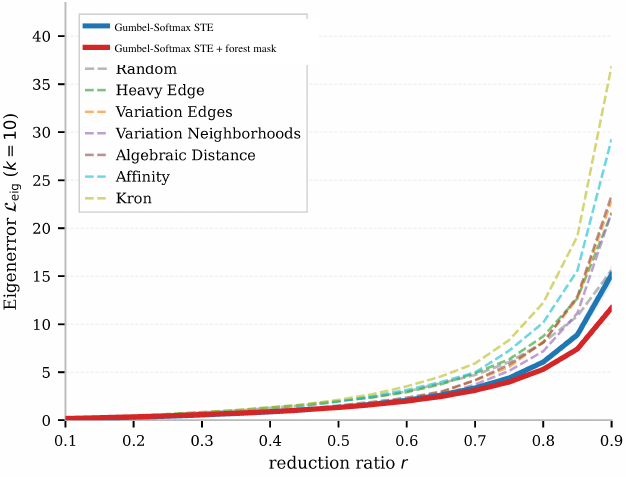}\caption{Proteins}\end{subfigure}\hfill
  \begin{subfigure}{0.49\textwidth}\includegraphics[width=\linewidth]{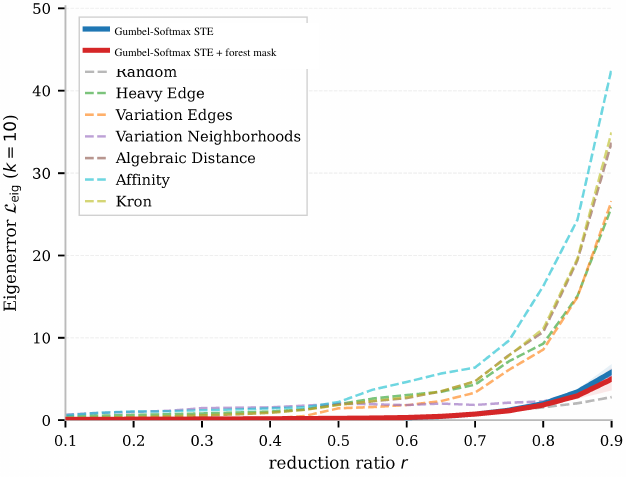}\caption{Collab}\end{subfigure}
  \par\medskip
  \begin{subfigure}{0.49\textwidth}\includegraphics[width=\linewidth]{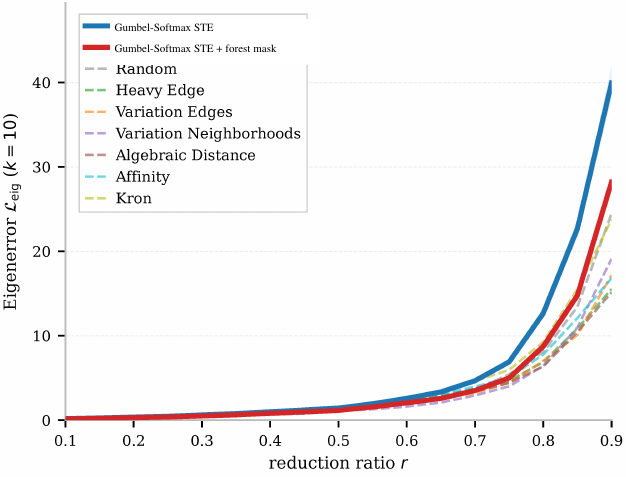}\caption{Enzymes}\end{subfigure}\hfill
  \begin{subfigure}{0.49\textwidth}\includegraphics[width=\linewidth]{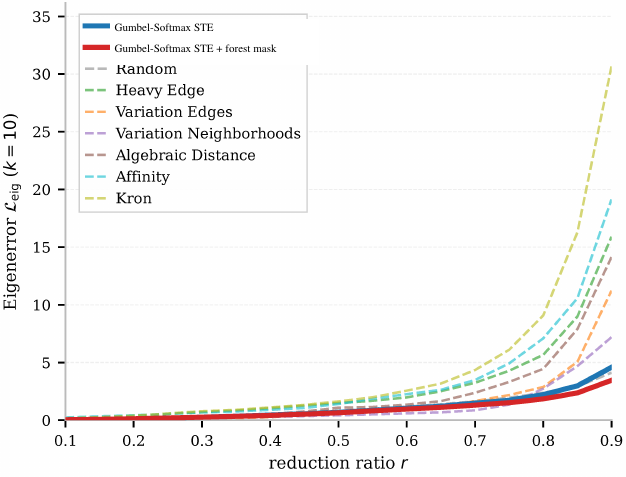}\caption{SBM}\end{subfigure}
  \caption{Unnormalized Laplacian eigenerror vs.\ $\redratio$ ($k=10$).
  Lower is better.
  Learned methods are shown as thicker solid lines, while random and classical
  baselines are shown as thinner dashed lines.}
  \label{fig:unnormalized-lines}
\end{figure}

\Cref{fig:unnormalized-lines} reports a supplementary evaluation over a finer
grid of reduction ratios on four datasets. Models are trained with the quadratic
loss and evaluated by eigenerror with $k=10$.

\section{Normalized spectrum}
\label{app:normalized}

\begin{figure}[H]
  \centering
  \begin{subfigure}{0.49\textwidth}\includegraphics[width=\linewidth]{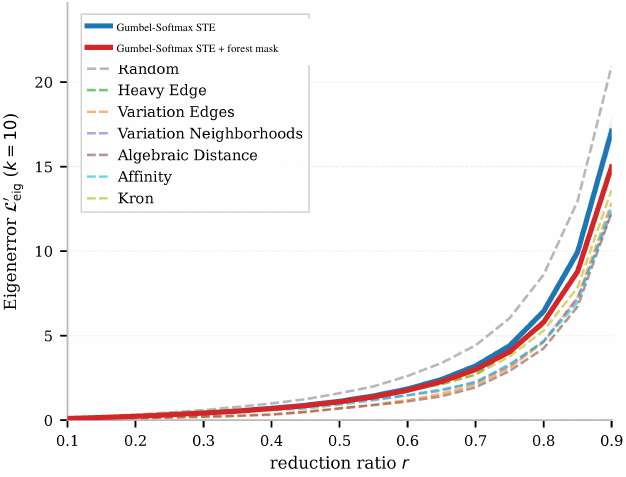}\caption{Proteins}\end{subfigure}\hfill
  \begin{subfigure}{0.49\textwidth}\includegraphics[width=\linewidth]{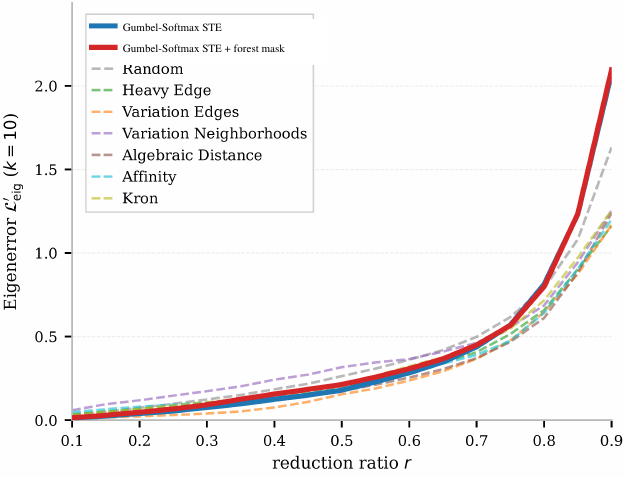}\caption{Collab}\end{subfigure}
  \par\medskip
  \begin{subfigure}{0.49\textwidth}\includegraphics[width=\linewidth]{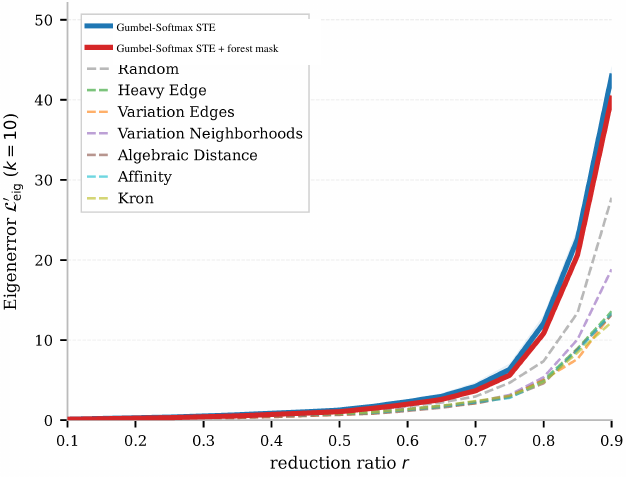}\caption{Enzymes}\end{subfigure}\hfill
  \begin{subfigure}{0.49\textwidth}\includegraphics[width=\linewidth]{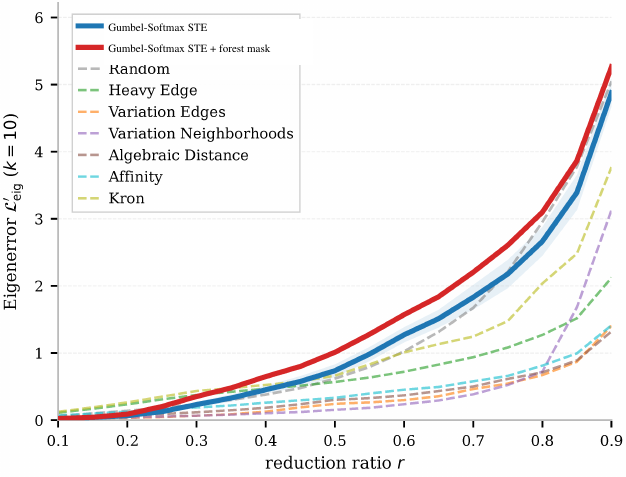}\caption{SBM}\end{subfigure}
  \caption{Normalized Laplacian eigenerror vs.\ $\redratio$ ($k=10$). Learned
  methods are shown as thicker solid lines, while random and classical baselines
  are shown as thinner dashed lines.}
  \label{fig:normalized}
\end{figure}

\Cref{fig:normalized} evaluates preservation of the normalized Laplacian
spectrum. The learned methods' advantage is less consistent than in the
unnormalized evaluation and varies with the dataset and reduction ratio. Degree
normalization changes the effect of a contraction on the Laplacian, but these
experiments do not isolate the cause of the performance differences.

\section{Downstream spectral clustering}
\label{app:clustering}

\begin{figure}[H]
  \centering
  \begin{subfigure}{0.49\textwidth}\includegraphics[width=\linewidth]{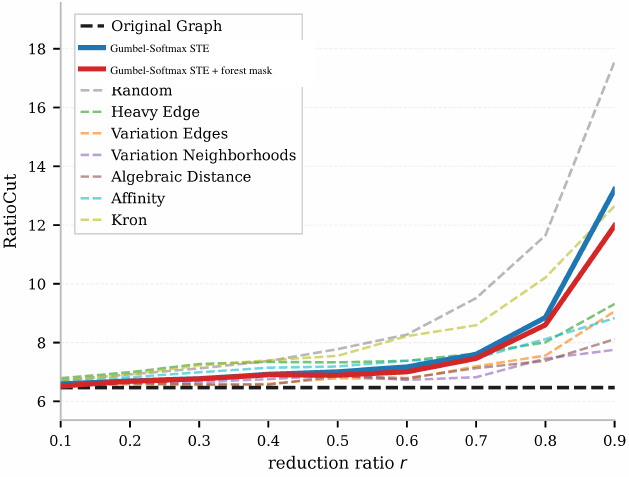}\caption{Proteins}\end{subfigure}\hfill
  \begin{subfigure}{0.49\textwidth}\includegraphics[width=\linewidth]{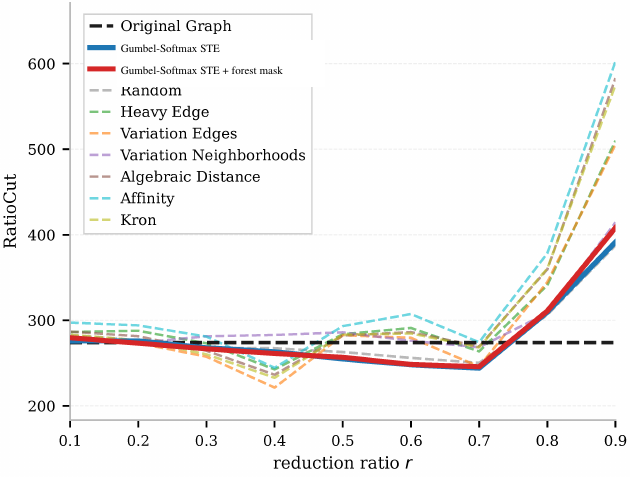}\caption{Collab}\end{subfigure}
  \par\medskip
  \begin{subfigure}{0.49\textwidth}\includegraphics[width=\linewidth]{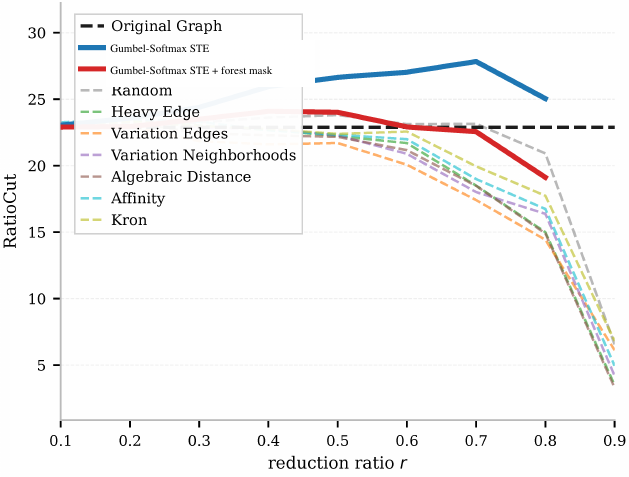}\caption{Enzymes}\end{subfigure}\hfill
  \begin{subfigure}{0.49\textwidth}\includegraphics[width=\linewidth]{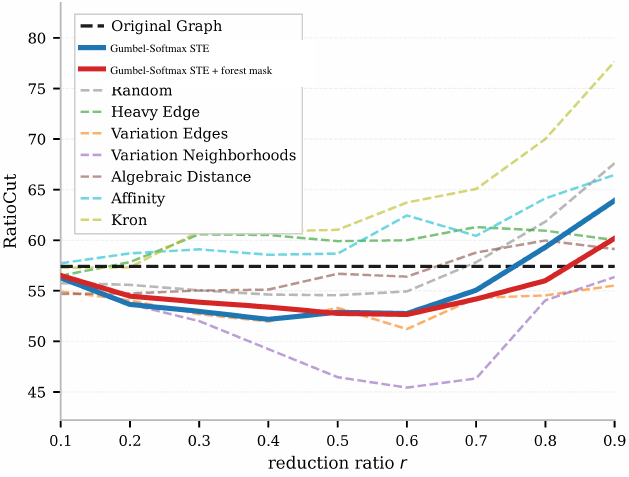}\caption{SBM}\end{subfigure}
  \caption{Downstream spectral clustering: RatioCut vs.\ $\redratio$ ($c=10$),
  lower is better. Learned methods are shown as thicker solid lines, while random
  and classical baselines are shown as thinner dashed lines.}
  \label{fig:clustering}
\end{figure}

We run spectral clustering with $c=10$ clusters on each coarse graph, assign
its labels to the original nodes through $\mP$, and evaluate the resulting
partition by RatioCut. \Cref{fig:clustering} compares methods over reduction
ratios from $0.1$ to $0.9$, with clustering on the original graph as a reference.
The learned operators are competitive on \textsc{Proteins} and \textsc{Collab}
but do not consistently outperform the baselines, particularly on \textsc{SBM}.
The quadratic training loss and eigenerror evaluation do not directly optimize
RatioCut; training with a clustering objective is a possible next step.

\end{document}